\pdfoutput=1
\documentclass[10pt,twocolumn,letterpaper]{article}

\usepackage{wacv}

\newcommand{\stackhead}[1]{\begin{tabular}[b]{@{}c@{}}#1\end{tabular}}

\definecolor{wacvblue}{rgb}{0.21,0.49,0.74}
\usepackage[pagebackref,breaklinks,colorlinks,allcolors=wacvblue]{hyperref}
\usepackage[capitalize]{cleveref}
\usepackage[accsupp]{axessibility}

\def\wacvPaperID{275}
\def\confName{WACV}
\def\confYear{2027}

\newcommand{\benchname}{EgoShift\xspace}
\newcommand{\artifacturl}{\url{https://github.com/UTSA-VIRLab/EgoShift}}
\newcommand{\awardnumber}{IIS-2316240}

\title{\benchname: Bounding the Action-Only Shortcut in Egocentric
       Spatial Updating for Vision--Language Models}

\author{%
  Faisal Ahmed \qquad John Quarles \qquad Kevin Desai\\
  Department of Computer Science, University of Texas at San Antonio\\
  {\tt\small \{faisal.ahmed, john.quarles, kevin.desai\}@utsa.edu}
}

\hypersetup{%
  pdftitle={EgoShift: Bounding the Action-Only Shortcut in Egocentric Spatial Updating for Vision-Language Models},
  pdfauthor={Faisal Ahmed, John Quarles, Kevin Desai},
  pdfsubject={IEEE/CVF Winter Conference on Applications of Computer Vision (WACV) 2027},
  pdfkeywords={benchmark, vision-language models, egocentric perception, spatial updating, shortcut learning, dataset}
}

\begin{document}
\AddToShipoutPicture*{\AtPageLowerLeft{\raisebox{0.42in}{\makebox[\paperwidth]{%
  \parbox{0.82\paperwidth}{\centering\scriptsize
  \copyright~2027 IEEE. Personal use of this material is permitted. Permission from
  IEEE must be obtained for all other uses, in any current or future media, including
  reprinting/republishing this material for advertising or promotional purposes,
  creating new collective works, for resale or redistribution to servers or lists,
  or reuse of any copyrighted component of this work in other works.}}}}}
\twocolumn[{%
  \renewcommand\twocolumn[1][]{##1}%
  \maketitle
\centering
  \includegraphics[width=\textwidth]{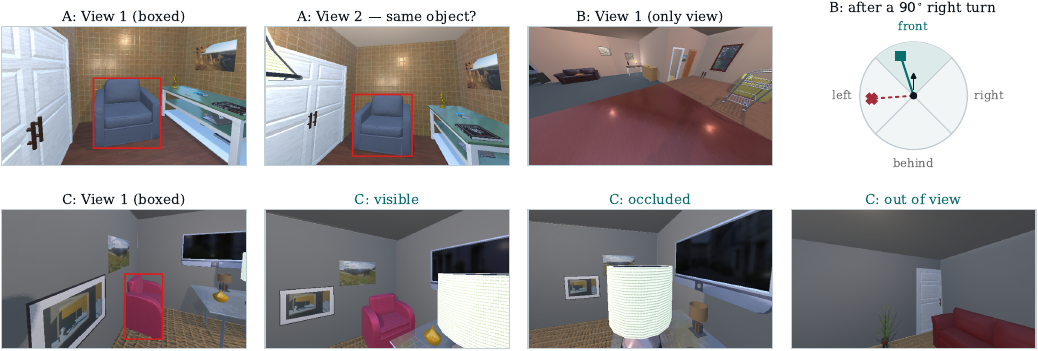}
  \vspace{-7mm}
  \captionof{figure}{Examples from \benchname, all from the development split. The red
rectangle is the \emph{box}, which marks the object in question. On the Task-B
dial, teal is the correct answer and red is the answer a model gets by assuming
the cart started straight ahead. In the Task-C occluded view a desk lamp
$0.80$\,m from the camera covers the chair. Walls, doors and windows are never
allowed to be the covering object.}
  \label{fig:tasks}
  \vspace{4mm}
}]
\begin{abstract}
Robots and augmented-reality systems must track objects as their cameras move.
A model may name an object correctly yet place it in the wrong direction after
the camera turns. Recent benchmarks test this ability. They report one pooled
accuracy per model, and guard against guessing with balanced answers, human
references and text-only controls. By that measure the strongest
models look close to solving the task. We show that a pooled score hides a
failure those guards do not catch. These benchmarks ask where an object will be
after a stated camera turn, and that turn alone rules out some answers. A
model can therefore score well from the turn and never use the image. We call
this an action-only shortcut. We present \benchname, a benchmark of
$12{,}786$ questions in simulated indoor scenes. A model must match an object across
two views, say where it lies after a stated turn, and judge whether it is
visible, out of view, or hidden. Our main contribution is a
test for the shortcut. The camera geometry determines which answers each
turn can produce. We compute the highest score the shortcut can reach, then
build every turn to sit exactly there. The test catches what the usual guards miss.
An earlier version of our data looked balanced, yet a system that saw only the
stated turn scored $72.3\%$. Across $36$ systems, accuracy does not fall as the
turn grows larger. At $90^\circ$ and $180^\circ$ no frontier configuration
scores above $50\%$, and most give the same answer they give with no image. Trained annotators score far higher. A benchmark whose questions state an
action should report accuracy per action. A pooled number reports progress that has
not happened. The benchmark, model responses and audit code are public at \artifacturl.
\end{abstract}
\vspace{-5mm}
\section{Introduction}
\label{sec:intro}

A teapot sits on the table in front of you. Turn $90^\circ$ to the right and it
is on your left. The teapot has not moved; you have. Robots and
augmented-reality assistants do this constantly. They must also tell whether an
object has left the camera's view or is hidden behind something else. \Cref{fig:tasks} shows an example from \benchname, where a
$90^\circ$ turn moves a cart from the right of the view to straight ahead.

Several recent benchmarks test this ability
\cite{kim2026scope,yang2025mmsi,li2025viewspatial}. They report one pooled
accuracy per model, and they use the usual controls against guessing: balanced
answer choices, a text-only arm, and a human reference score. By these measures the strongest
vision--language models now look close to solving the task. We find that the
pooled score hides a failure those guards do not detect.

The cause is a shortcut in questions that name an action. When a
question states how far the camera turned, that turn alone makes some answers
likelier than others. A model can then answer well from the action and never
look at the image. We call this an \emph{action-only shortcut}. This shortcut is a
form of the language priors in visual question answering
\cite{goyal2017vqav2,gururangan2018annotation}. It is also the kind of leak
benchmark designers are told to remove before release \cite{tst2025trainontest}.
Answer balancing does not remove it. The
imbalance is inside each turn, not across the whole question set. We address it
with a number we compute in advance and build the benchmark to match.

\benchname is a benchmark of $12{,}786$ held-out questions in simulated indoor
scenes built with AI2-THOR and ProcTHOR
\cite{kolve2017ai2thor,deitke2022procthor}. It has three tasks
(\cref{fig:tasks}), with $5{,}838$, $1{,}098$ and $5{,}850$ questions
respectively. Task~A shows two views and asks whether a
marked object is the same one. It is a control. Task~B shows one view, states a camera
turn, and asks where the object will be afterwards, without showing it.
This is the primary task. Task~C asks whether an
object seen earlier is still visible, has left the view, or is hidden.

For each turn angle and direction in Task~B, we compute the highest score a
predictor can reach from the action alone. Five angles and two directions give ten such groups, and we build each to have
exactly that score (\cref{sec:floor}). The value follows from
the geometry and is fixed before any model runs, so it cannot be adjusted to
suit a result. This check is not redundant with the usual ones. An earlier version of our data
was balanced by every conventional measure, yet an action-only predictor
scored $72.3\%$ on it (\cref{sec:leak}).

Perspective change, spatial updating, occlusion, human references and text-only
baselines all appear in recent benchmarks, SCOPE most directly
\cite{kim2026scope}. None of them derives the exact score the stated action alone can reach,
turn by turn, before any model is evaluated. \benchname adds that derivation,
and it lets us report accuracy one action at a time. The recipe is not specific to \benchname. Any
benchmark whose questions state an action can compute the score reachable from
that action alone. It can then build against that score before balancing. In summary, we make three contributions.

\begin{enumerate}
  \item \textbf{A construction test for the action-only shortcut.} We define
    the shortcut precisely, derive the best score it can reach for each turn, and
    require the built data to match that value. We release the derivation, an
    independent checker, and a record of which scenes were ever used during
    development. The test found a
    $72.3\%$ shortcut in data that conventional answer balancing had passed.

  \item \textbf{\benchname.} A three-task benchmark of $12{,}786$ questions
    covering cross-view identity, direction after a stated turn, and visibility.
    Development and test questions come from separate rooms, and all three tasks
    carry a trained-human reference.

  \item \textbf{A per-action analysis of $36$ systems.} We show that pooled
    accuracy hides a failure confined to $90^\circ$ and $180^\circ$, where no
    frontier configuration scores above $50\%$. Nearly every frontier error matches
    one rule: a model that assumed the object lay straight ahead, then applied
    the stated turn, would give the same answer. At those two turns the models return their no-image answer. People find those turns hard too, but never fall to that score.
    Raising the reasoning budget does not help.
\end{enumerate}
\section{Related Work}
\label{sec:related}

\paragraph{Keeping benchmarks from being solved the wrong way.}
CLEVR \cite{johnson2017clevr} rendered every scene programmatically, so an
answer can be checked against the known scene state rather than against a
label. GQA \cite{hudson2019gqa} and VQA v2 \cite{goyal2017vqav2} then
addressed a different problem: a model can answer from the question alone. They
used scene graphs and paired images to even out the answer priors. Work on
question-only bias \cite{agrawal2018dont}, annotation artifacts
\cite{gururangan2018annotation} and shortcut learning
\cite{geirhos2020shortcut} showed how general the problem is. Adversarial
filtering \cite{lebras2020adversarial} responded by training a model to find
the shortcut, then removing the questions it catches. Test-set Stress-Test and Iterative
Bias Pruning \cite{tst2025trainontest} make the same argument for benchmark
designers today: train blind predictors on
the fields a benchmark publishes, then remove the questions they exploit. How
far it goes depends on how well a learned predictor performs.

\benchname instead bounds one shortcut we can write down in advance:
answering from the stated camera turn with no image at all. We declare the
camera geometry, so the best score that shortcut can reach follows from that
geometry, not from any model. We hold each turn to that score. The two
approaches answer different questions and we use ours alongside learned attacks,
not in place of them.

Exact labels are not enough on their own. Work on unanswerable
questions \cite{gurari2018vizwiz} and on re-annotating test sets
\cite{recht2019imagenet,beyer2020imagenet,northcutt2021labelerrors} shows that
items which are ambiguous to people can move both scores and rankings. We
therefore check labels against the simulator and check answerability against
raters, and report what the raters scored.

\vspace{-4mm}
\paragraph{Spatial benchmarks, and what they already cover.}
Early diagnostics found that models fail on static spatial relations
\cite{liu2023vsr,kamath2023whatsup}. Later suites widened the target to metric
3D, perspective taking and multi-task spatial reasoning
\cite{ma2025_3dsrbench,yang2024vsibench,jia2026omnispatial,wang2025site}, and
SpatialScore alone spans 30 tasks \cite{wu2026spatialscore}. \benchname is far
narrower and claims no broad coverage. OSI-Bench \cite{wu2026osi} moves out to the
open world, and \mbox{Unreal3DSpace} \cite{ma2026unrealspace} controls the scene
closely. We stay inside simulation because it gives us exact labels for
the camera's own motion.

\vspace{-4mm}
\paragraph{Turning the camera, and matching across views.}
Several benchmarks already ask what a scene looks like from somewhere else.
ViewSpatial-Bench \cite{li2025viewspatial}, SAT \cite{ray2025sat}, SpinBench
\cite{zhang2025spinbench} and CVT-Bench \cite{vellamcheti2026cvt} cover
perspective taking, rotation, and viewpoints whose image is withheld. SCOPE
\cite{kim2026scope} covers updating and occlusion across eight viewpoints, with
a text-only baseline, a human reference and correlations with embodied
evaluations. PCSR-Bench is the closest benchmark to ours by task, with 84,373 questions on
egocentric rotation, re-anchoring and visibility under a limited field of view
\cite{chen2026pcsr}. Ego-ST Bench extends egocentric evaluation to video
\cite{wu2026stthink}. We therefore do not claim viewpoint updating or
egocentric rotation as new.

The same holds for the other two tasks. Multi-image suites test what a model
builds from limited views \cite{yang2025mmsi,yin2025mindcube}. Cross-view work
covers correspondence, visibility and occlusion in real imagery
\cite{wang2026crossviewsuite,shah2026crossview,zhong2026reasonmatch,liu2026cvsbench}.
TriViewBench varies object count and occlusion in controlled synthetic scenes
\cite{chen2026triview}, and MindEdit-Bench asks what happens when an object
moves \cite{yu2026mindedit}. Task~A is accordingly a control and not a
contribution. Task~C differs from MindEdit-Bench in what moves: our camera
turns while the room stays still.

\vspace{-4mm}
\paragraph{Models built for spatial reasoning.}
A separate line of work improves the models rather than the benchmarks. It
includes multi-frame training \cite{xu2026multispatial}, cross-view supervision that
transfers to manipulation \cite{jeong2026xvr}, reinforcement learning aimed at
transformations \cite{li2026starr1}, latent 3D imagination
\cite{chen2026think3d} and camera-guided fusion \cite{zhao2026spacemind}. SITE
and SCOPE relate benchmark scores to embodied evaluations
\cite{wang2025site,kim2026scope}. For this reason our panel includes
spatially tuned checkpoints. We report no downstream result of our own.

\vspace{-4mm}
\paragraph{Where that leaves \benchname.}
\benchname introduces no new spatial task. SCOPE \cite{kim2026scope} and
PCSR-Bench \cite{chen2026pcsr} are the closest by task. SCOPE reports updating
and occlusion across eight viewpoints, and PCSR-Bench reports egocentric
rotation and limited-field-of-view visibility. \benchname adds a construction
target instead. We compute the highest score the action-only shortcut can reach
and hold every turn to it. We then test the items separately for other
shortcuts, and for whether people can answer them. The supplement compares \benchname with
the closest benchmarks, one by one.
\section{Building \benchname}
\label{sec:benchmark}

\benchname holds $12{,}786$ held-out questions across $3{,}650$ rooms, with a
further $15{,}761$ released for development. Table~1 of the supplement gives the
composition of each task.

\subsection{Scenes and camera}
\label{sec:generation}

Scenes are furnished indoor rooms generated with AI2-THOR and ProcTHOR
\cite{kolve2017ai2thor,deitke2022procthor} and rendered at $640{\times}480$. The
rooms are simulated, so they contain no people and no personal information.
We restrict the camera, and we restrict it most for Task~B. Every Task-B image is taken at standing
height, with a constant $30^\circ$ downward tilt and a $120^\circ$ vertical
field of view. The stated turn is a rotation about the vertical axis, made from
that same spot. Only the heading changes. That is why the
construction test in \cref{sec:floor} is possible: the set of answers a turn can
produce is then finite, and we can compute it exactly. Tasks A and C show two views, and for those the camera also moves across the
floor. Neither task states a turn, so nothing in the derivation depends on
their poses.

The rooms are simulated, so we do not read the answer off the image. The
simulator reports which pixels belong to which object, where each object sits in
three dimensions, and where the camera is pointing. We re-render every saved
pose and take the answer from that record rather than from the stored scene
description. The re-render caught an earlier build that recorded a $90^\circ$
field of view for $120^\circ$ frames.

\subsection{The three tasks}
\label{sec:tasks}

The three tasks answer different questions and are never combined into a single
score. The held-out sets draw on $3{,}119$, $736$ and $1{,}334$ rooms and cover
$28$, $45$ and $49$ object categories. Only Task~B states an action, and \cref{sec:floor}
derives the score that action can reach on its own.

All three ask a multiple-choice question with a fixed answer set, so scoring
needs no judgement about free text. Each task uses a single question template. Only
the object named changes, and for Task~B the size and direction of the turn. We shuffle the answer options in every question, so a model that always picks
the first option scores at the chance rate. In the held-out sets each answer
appears first about as often as expected. The largest deviation is $2.2$
percentage points. Task~A also shuffles which image is
View~1.

\vspace{-4mm}
\paragraph{Task A, the control: is it the same object?}
Two images of one room each show a rectangle drawn around an object of the same
kind, say two chairs. We call this rectangle the \emph{box}. It tells
the model which object the question is about. The model answers whether the two
boxes contain the same physical object or two different ones. A target must show at least $2{,}000$
pixels and a tenth of its silhouette in both views, so neither box holds a
fragment too small to identify.

Task A checks that a model can find a boxed object and match it across two
views under this renderer. A low Task-B score therefore cannot be blamed on the
imagery.

An earlier build had a cue that we removed. Targets fully visible in both views
were nearly always \emph{different}. A \emph{different} question shows two fully
visible objects. A \emph{same} question shows one object twice, and the second
view usually cuts part of it off. We select these
questions to remove that cue. We match \emph{same} against \emph{different} within object type, and
within bins of smallest coverage, largest coverage and distance of the box from
the image centre. Every object type then has equal numbers of both answers.
The class prior and object type alone therefore each score $50\%$, and the two
answers end with almost the same coverage. When we withhold the images, or give only one,
the frontier configurations score at the chance rate (\cref{sec:controls}).

Two things remain unsettled. A finer selection matches on continuous statistics
rather than bins, and gives a smaller question set that we have not adopted. We
have also not run a classifier trained on the remaining visibility statistics.
Both belong with the learned attacks in \cref{sec:limitations}.

\vspace{-4mm}
\paragraph{Task B, the primary task: where is it after you turn?}
The model sees one image and a question naming the target by kind, for example
\emph{the sofa}. We draw no box. On all $1{,}098$ held-out questions only one
object of that kind is visible, so the name is enough.
The question states an in-place turn of $30^\circ$, $60^\circ$, $90^\circ$,
$120^\circ$ or $180^\circ$, left or right. It then asks where the object will be:
in front, behind, to the left, or to the right. We never show the view after the turn. A model
must take the object's direction in the image and update it by the stated
turn.

Three conditions make the answer unambiguous, and all three hold on every
held-out question. The target shows at least $2{,}500$ pixels, median $3{,}807$,
and at least $80\%$ of its silhouette. All eight corners of its
three-dimensional box land in the same answer after the turn, not merely its
centre. The nearest corner is at least $15^\circ$ from the boundary
between two answers, median $26^\circ$, so no question is a near-tie. The
questions are also spread widely. No two share a target object or a source
image, no room contributes more than two, and no category accounts for more
than $55$ of the $1{,}098$.

\vspace{-4mm}
\paragraph{Task C: can you still see it?}
The first image boxes a target. The second shows the same room after the camera
has turned. The model answers \emph{visible}, \emph{out of view}, or
\emph{occluded}. We calculate the correct answer from the simulator. A target counts as visible
when at least $300$ of its pixels are drawn, about a tenth of a percent of the
frame. That threshold comes from the raters. An
earlier build used $30$ pixels, and every visible-class error the panel made was
on a question showing fewer than $300$. When no pixels are drawn, the target is out
of view if its whole three-dimensional extent lies outside the region the camera
can see. It is occluded if it lies inside that region and a nearer object covers
it, and that object may not be a wall, door or window.

Task C questions come in matched triples. For each target we build one question
per answer. All three share the same first image and use different second
images, so the held-out set has exactly $1{,}950$ questions per answer. Every
target appears once with each answer. A model that guesses the most common class
therefore scores $1/3$, and so does a model that recognises the target and
recalls its usual answer. That is a property we build in, not a claim that Task~C has no other
shortcuts.

\subsection{Bounding the action-only shortcut}
\label{sec:floor}

The turn stated in a Task-B question rules out some answers on its own. A system
that never sees the image can therefore score better than chance by answering
the most likely direction for each turn. We call this the \emph{action-only shortcut}. Tasks A
and C state no action, so they have no equivalent shortcut, and the balancing
above protects them instead. We make the shortcut explicit, compute the highest
score it can reach, and hold the built data to that score.

\begin{figure}[t]
\centering
\includegraphics[width=\columnwidth]{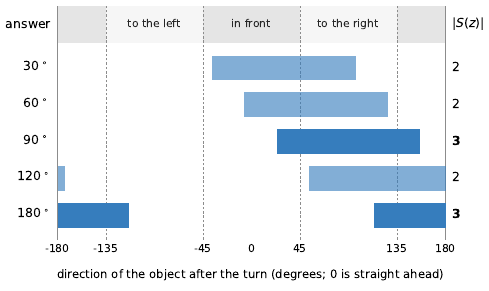}
\caption{Why some turns allow three answers and others allow two. Dashed lines
are the boundaries between the four answers, at $\pm45^\circ$ and
$\pm135^\circ$. Each bar is the band of directions the object can occupy after a
left turn of that size. The bands start from the $66.5868^\circ$ band that
construction allows. Right turns mirror it.}
\label{fig:geometry}
\end{figure}

\vspace{-4mm}
\paragraph{The shortcut, stated precisely.}
Write $z=(r,d)$ for the turn stated in the question, where $r$ is its size and
$d$ its direction. Five sizes and two directions give ten such pairs, and we call
each one a \emph{cell}. Consider a predictor given $z$ and nothing else, not the image, the scene, the
object, the camera pose or the wording. For each $z$, its best strategy is to answer
whichever direction is most common among that turn's questions. We call its
accuracy the \emph{action-only ceiling}, and we want it as low as the geometry
allows.

Let $S(z)$ be the set of answers cell $z$ can actually produce, given the
range of starting directions construction allows. Write $p(z)$ for the fraction
of questions in cell $z$. If answers were spread evenly
over $S(z)$, the ceiling would be $C_{\mathrm{even}}=\sum_z p(z)/|S(z)|$. A
finite set of questions cannot spread them perfectly. Let $n_z$ be the number of questions in
cell $z$, and let $N=\sum_z n_z$ be the total. In each cell, some answer
must then occur at least $\lceil n_z/|S(z)|\rceil$ times. The lowest score the
shortcut can be held to is therefore
\begin{equation}
  C
  =\frac{1}{N}\sum_z\left\lceil\frac{n_z}{|S(z)|}\right\rceil
  \label{eq:finite-target-method}
\end{equation}
A build meets this ceiling only under two conditions. Every answer that occurs
must lie in $S(z)$, and the most common answer in each cell must occur exactly
$\lceil n_z/|S(z)|\rceil$ times. Answer balancing across the whole set does
not achieve either, because the imbalance that matters is inside individual
cells.

\vspace{-4mm}
\paragraph{Which answers a turn can produce.}
$S(z)$ depends on how far off-centre the target may start. Construction requires
the target's centre to lie within $66.5868^\circ$ of straight ahead. We did not choose that
figure. It is the horizontal half-angle of a $640{\times}480$ frame at a $120^\circ$
vertical field of view, $\arctan\!\big((640/480)\tan 60^\circ\big)$. It was
written into the build before the poses were replayed. Under it, the
numbers of reachable answers at $30^\circ$, $60^\circ$, $90^\circ$, $120^\circ$
and $180^\circ$ are $2$, $2$, $3$, $2$ and $3$, for either direction.
\Cref{fig:geometry} shows why. A turn shifts the whole band of starting
directions around the circle, and the band covers three answers only at
$90^\circ$ and $180^\circ$. A larger turn does not widen the band, so
a larger turn is not a harder question.

Two independent implementations compute $S(z)$: an interval derivation, and an
enumerator that sweeps $200{,}000$ starting directions. They share configuration
values but no code. We run both over ten camera configurations, $96$ cells in
all, and they agree on every one. Ours is one of the ten. Six of the rest vary
the starting band width, from $45^\circ$ to $75.1^\circ$, or rotate the
answers by $15^\circ$. Three vary the turn set. The width matters most, because we picked
that value and the derivation must change with it. It does change:
at $45^\circ$ only one answer is possible in four of the ten cells, and the
ceiling for an equal mixture rises to $70\%$. At $75.1^\circ$ it drops
to $1/3$.

\begin{table}[t]
\centering
\setlength{\tabcolsep}{4pt}
\resizebox{\columnwidth}{!}{%
\begin{tabular}{@{}lrrrrr@{}}
\toprule
\stackhead{Turn $z$} & \stackhead{questions\\$n_z$} & \stackhead{answers\\$|S(z)|$}
 & \stackhead{cell\\ceiling} & \stackhead{commonest\\answer} & met \\
\midrule
$30^\circ$ left    & 135 & 2 & 68 & 68 & \checkmark \\
$30^\circ$ right   & 135 & 2 & 68 & 68 & \checkmark \\
$60^\circ$ left    & 135 & 2 & 68 & 68 & \checkmark \\
$60^\circ$ right   & 135 & 2 & 68 & 68 & \checkmark \\
$90^\circ$ left    & 117 & 3 & 39 & 39 & \checkmark \\
$90^\circ$ right   & 117 & 3 & 39 & 39 & \checkmark \\
$120^\circ$ left   & 134 & 2 & 67 & 67 & \checkmark \\
$120^\circ$ right  & 134 & 2 & 67 & 67 & \checkmark \\
$180^\circ$ left   &  28 & 3 & 10 & 10 & \checkmark \\
$180^\circ$ right  &  28 & 3 & 10 & 10 & \checkmark \\
\midrule
Total & 1,098 & -- & 504 & 504 & 10/10 \\
\bottomrule
\end{tabular}}
\caption{The Task-B held-out set, one row per turn. The ceiling
$\lceil n_z/|S(z)|\rceil$ is the fewest questions the most common answer can
cover, and ``commonest'' is how many it does cover. They match in every row,
holding the shortcut to $504/1{,}098=45.90\%$. Few questions have $180^\circ$
geometry, so those rows are small (\cref{sec:constructibility}).}
\label{tab:cells}
\end{table}
The held-out set meets the ceiling in all ten cells (\cref{tab:cells}), holding
the shortcut to $504/1{,}098=45.90\%$. We use that figure throughout because it
counts every question once. The ten per-cell rates average $43.96\%$, and
$C_{\mathrm{even}}$ is $45.60\%$.

\label{sec:leak}

Two earlier builds passed conventional balance checks and failed this test.
The first was balanced on every conventional measure: the most common answer
overall scored $25.0\%$, and so did the most common answer per turn direction. Yet
a predictor using turn size together with direction scored
$833/1{,}152=72.3\%$, because some cells held only part of the answer set their
geometry allowed. That build differs from the released one in other ways,
so it is not a controlled measure of what the construction changed. The second was balanced to $43.33\%$ by the even-spread
formula. When we replayed its poses, $304$ of its $988$ source rows violated the
centring condition that formula assumes. Balanced margins are not
enough, and a calculation from geometry is only as reliable as the assumptions
we check it against. We evaluate neither build anywhere in this paper.

\label{sec:constructibility}
The same geometry explains why the cells differ in size. The two $180^\circ$
cells hold $28$ questions each, against $117$ to $135$ elsewhere. Those answers
need the target to start between $45^\circ$ and the edge of the permitted band,
and the $15^\circ$ boundary margin leaves only about $6.5^\circ$ of that
usable. We mined the available questions first, and the
supply set the cell sizes. The build recorded the smaller cells and recomputed
\cref{eq:finite-target-method} before any model ran, so the ceiling is specific
to this build and could not be adjusted afterwards.

\subsection{Splits, availability and license}
\label{sec:exposure}

Questions used for development and questions held out for testing never come
from the same room. We match rooms by content rather than by filename, so a
room saved under two names counts once. The $8{,}199$ identifiers reduce to
$8{,}198$ distinct rooms, and no room appears in both roles.

We also track which rooms we ourselves have looked at. A record marks $3{,}715$
rooms whose outcomes we saw during evaluation, annotation, pilot analysis or
inspection by the authors. We draw held-out questions only from the remainder,
and the audit reports zero seen rooms in every held-out split. This accounts for
our own history with the data, not for what a model may have seen in
pretraining.

\vspace{-4mm}
\paragraph{Availability and license.}
The public artifact at \artifacturl is reachable without
contacting us. It holds the questions for every split, the development answers,
the construction, scoring and audit tools, and every raw model response behind
our tables. A reader can therefore recompute our numbers instead of trusting
them. We withhold only the held-out answer key, which keeps the benchmark
usable as a test. The artifact ships Croissant metadata with the
Responsible AI fields. Our annotations, questions and audit outputs use the
CC-BY-4.0 license. We redistribute the rendered frames under the upstream
Apache-2.0 terms. We audited all $9{,}838$ staged houses, and all $1{,}465$
distinct object assets in them come from the AI2-THOR library. No artifact
contains a human response file, a participant name or a pseudonym map. The supplement's datasheet gives the contents and release plan.
\vspace{-4mm}
\section{Model and Human Results}
\label{sec:results}

We evaluated 36 systems (\cref{tab:model-results}). Twelve are configurations of
current proprietary models. Three of those twelve are the same model rerun at a
raised reasoning setting. The
rest are open-weight models and checkpoints tuned for spatial reasoning. Where
we compare open-weight models by size, \emph{larger} means $32$ to $78$ billion
parameters and \emph{smaller} means $2$ to $14$ billion. We score Task A on a
fixed 1,192-question subset, Task B on its complete 1,098-question held-out set,
and Task C on a 1,200-question subset drawn as whole matched triples.
Per-class accuracy for all 36 systems is in the supplement.

\begin{table}[t]
\centering
\scriptsize
\setlength{\tabcolsep}{4pt}
\begin{tabular}{@{}lrrr@{}}
\toprule
\textbf{Model} & \textbf{A} & \textbf{B} & \textbf{C} \\
\midrule
Gemini 3 Pro (thinking) & 91.4 & \textbf{83.6} & 88.0 \\
Gemini 3 Flash & \textbf{96.6} & 83.5 & \textbf{89.3} \\
Gemini 3 Pro & 91.8 & $81.9^{\dagger}$ & $88.2^{\dagger}$ \\
Claude Fable 5 & 94.8 & 81.4 & 88.4 \\
GPT-5.6 Sol (thinking) & 93.2 & 81.1 & 88.0 \\
Claude Opus 5 (extended) & 95.1 & 80.2 & 84.3 \\
Claude Opus 5 & 91.6 & 80.1 & 83.2 \\
Claude Sonnet 5 & 92.6 & 77.1 & 75.8 \\
GPT-5.6 Sol & 93.4 & 76.3 & 87.2 \\
Gemini 3 Flash Lite & 96.2 & 53.0 & 67.3 \\
Claude Haiku 4.5 & 71.2 & 45.4 & 38.8 \\
GPT-5.1 & 90.8 & $42.0^{\dagger}$ & 73.1 \\
\midrule
InternVL3-38B & 96.1 & 65.1 & 65.2 \\
Qwen3-VL-32B & 95.6 & 47.7 & 59.3 \\
SenseNova-SI-1.3-Qwen3-VL-8B & 93.6 & 33.3 & 61.7 \\
Qwen2.5-VL-7B & 60.8 & 18.9 & 41.4 \\
\midrule
Nominal random & 50.0 & 25.0 & 33.3 \\
Action-only ceiling & -- & 45.9 & -- \\
\bottomrule
\end{tabular}
\caption{Main-arm accuracy (\%). Twelve frontier configurations above the rule,
four open-weight systems below. All 36 are in the supplement. Parse failures
count as incorrect, as do the $^{\dagger}$ cells, where a retry returned a
second valid answer on six GPT-5.1 Task-B and on twenty-three and ten Gemini 3
Pro Task-B and Task-C questions.}
\label{tab:model-results}
\end{table}

\subsection{Accuracy does not fall as the turn grows larger}
\label{sec:rotation}

\begin{figure*}[t]
\centering
\includegraphics[width=\textwidth]{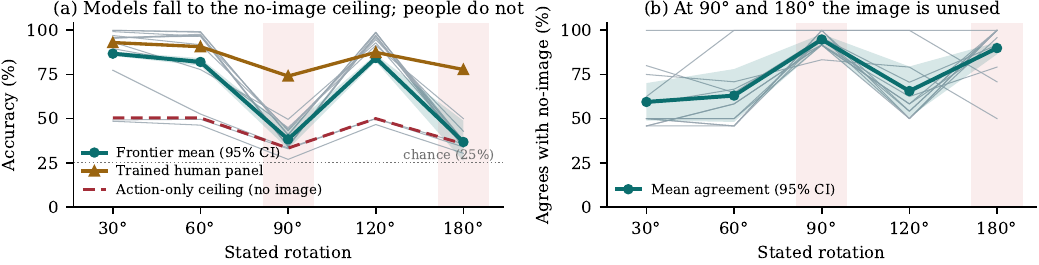}
\caption{(a) Task-B accuracy against stated rotation. Thin lines are the twelve
frontier configurations. (b) The percentage of answers identical to the same
model's answer with no image.}
\label{fig:rotation}
\end{figure*}

Over the twelve frontier configurations, Task-B accuracy averages 86.8\% at
$30^\circ$, 82.1\% at $60^\circ$ and 84.3\% at $120^\circ$, but only 38.3\% at
$90^\circ$ and 36.8\% at $180^\circ$ (\cref{fig:rotation}). The 95\%
scene-clustered bootstrap intervals over 2,000 draws are [85.5, 88.1],
[80.0, 84.3], [82.3, 86.3], [32.8, 44.1] and [25.9, 48.8]. The $120^\circ$ and
$90^\circ$ intervals do not overlap, and no configuration exceeds 50.0\% at
either hard turn. The $180^\circ$ cell holds 56 questions, so we also report the
two hard turns together: 38.0\% over 290 questions, interval [32.9, 43.1]. A $120^\circ$ turn is answered correctly more than twice as
often as a $90^\circ$ one, so a pooled score hides the difference.

People find the same two turns harder, so the shape is not only about models. On
the 120 questions the panel and the models share, rater accuracy falls from
93.1\% at $30^\circ$ to 74.1\% at $90^\circ$ and 77.8\% at $180^\circ$. The
action-only ceiling separates them. Raters stay 41 to 42 percentage points above
that ceiling at both turns. The model average comes within 5.0 percentage points
at $90^\circ$ and within 1.1 at $180^\circ$.

\vspace{-4mm}
\paragraph{Models answer on the wrong axis rather than near the right answer.}
At $90^\circ$ Claude Opus 5 answers 100.0\% of the \emph{to the left} and
\emph{to the right} questions correctly, against 1.3\% of \emph{in front} and
2.6\% of \emph{behind}. At $180^\circ$ the pattern reverses, and Gemini 3 Flash
and Claude Fable 5 behave the same way. The stated turn decides
which axis is wrong.

One rule reproduces that pattern. We call it the \emph{straight-ahead rule}. The
model ignores where the target actually is, assumes it lies straight ahead, and
then applies the stated turn correctly. It predicts $\mathrm{zone}(\delta)$ for
a signed turn $\delta$. It matches 98.7\% of Claude Opus 5's answers at $90^\circ$ and 100.0\% at
$180^\circ$. It agrees with the correct answer only 33\% of the time there, and
about 50\% elsewhere. We rejected a simpler account, that
these models never update at all. A model that answered in the un-rotated starting
frame would score 25.0\%, and that rule matches what the models said on only
27--33\% of $90^\circ$ questions. The pattern therefore fits a rotation applied
to an assumed direction rather than to the one in the picture.
\Cref{sec:limitations} states what this evidence does and does not settle.

\begin{figure}[t]
\centering
\includegraphics[width=\columnwidth]{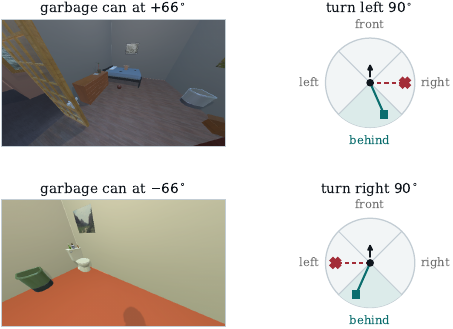}
\caption{Two held-out questions where the five strongest frontier configurations
all gave the same wrong answer. The correct answer is \emph{behind} in both
(teal). All five answered the side zone (red). The mirroring rules out a sign
error in our geometry.}
\label{fig:qualitative}
\end{figure}

\Cref{fig:qualitative} shows the substitution on a mirrored pair. There are
$127$ held-out questions at $90^\circ$ and $180^\circ$ where the five strongest
configurations all give the assumed-ahead answer.

\vspace{-4mm}
\paragraph{At $90^\circ$ and $180^\circ$ the picture does not change the answer.}
We can also test this without the rule. For each model we compare its answer
with its own no-image answer. Across the twelve frontier configurations the two
agree on 59.4\% of $30^\circ$ questions, 63.0\% at $60^\circ$ and 65.6\% at
$120^\circ$, against 94.8\% at $90^\circ$ and 89.9\% at $180^\circ$. The
intervals are [48.9, 70.1], [48.1, 78.1], [50.8, 79.5], [91.3, 97.9] and
[86.5, 93.2], from 24 questions per turn per model. This compares a model with itself on
identical questions, so neither model ranking nor question difficulty explains
the gap.

\vspace{-4mm}
\paragraph{Two kinds of error cover almost every frontier mistake.}
An error is \emph{assumed-ahead} when the answer is the one the rule predicts.
It is \emph{single-axis} when the model answers on one axis for more than 80\%
of questions and errs there. Together they cover 96.3\% of the 3,670 frontier
errors. Assumed-ahead alone accounts for 82.0\%, and for 86.9 to 100.0\% of the
errors made by the eight strongest configurations. These systems are not making
many different spatial mistakes. They are making one mistake repeatedly.

The proportions reverse for the smaller open models, where single-axis errors
dominate at 44.0\% and assumed-ahead explains 27.4\%. Held-out answers are
47.3\% left-or-right and 52.7\% front-or-behind, so a model answering almost
entirely on one axis is capped well below chance. That is why eleven of the 36
systems fall below the 25\% random rate without guessing randomly. It is also
why GPT-5.1, which answers left or right on 93\% of questions, ranks last in the
frontier group. Per-model tables are in the supplement.

\vspace{-4mm}
\paragraph{More reasoning does not help at the two hard turns.}
Three configurations ran at a raised reasoning setting against their own
default. All three already reason by default, so the contrast is one of degree.
Over the whole task, GPT-5.6 Sol gains 4.8 percentage points, Claude Opus 5 changes by 0.1, and Gemini 3 Pro loses 0.3. At $90^\circ$ and $180^\circ$
all three score lower: $-0.9$ and $-7.1$, $-0.4$ and $0.0$, $-2.1$ and $-1.8$.
The extra computation goes to turns other than the two where the failure
appears. The straight-ahead rule predicts this. Poor reasoning about a
direction the model had already located would not predict it.

\subsection{Controls and the human reference}
\label{sec:controls}

\paragraph{What the models score with the images withheld.}
Every control arm runs on the same 120 questions the annotators saw. With both
images withheld, the twelve frontier configurations average 46.1\% on Task A
against a 50.0\% random rate, and 29.7\% on Task C against 33.3\%. No system
exceeds 53.3\% or 35.8\%, against 71.2--96.6\% and 38.8--89.3\% for the same
systems on the same items with the images shown. Two fall below the random rate,
which we read as refusal rather than as guessing worse than chance. The twelve open models score
46.7--53.3\% and 31.7--35.0\% blinded, and one view leaves them at the chance
rate. A model cannot answer Tasks A and C from the wording or from a single
view.

Task B is different, because the turn a question states really does narrow the
answers. All twelve frontier configurations score between 42.5 and 44.2\%
blinded, mean 43.4\%, close to this subset's action-only ceiling. A spread of
1.7 percentage points across twelve systems makes that a property of the
questions, not of any model. A score above the 45.9\% ceiling is therefore not
evidence that a system used the image. The comparison in \cref{sec:rotation}
settles that.

\vspace{-4mm}
\paragraph{The trained-human reference.}
The institution's review board determined before collection that the study does
not constitute human subjects research requiring oversight. Nine paid lab
annotators worked from a written instruction sheet with practice items and
attention checks. They returned 25 complete sessions between 24 and 27 August
2026. One rater completed Tasks~B and C on 29 August, after that date. We added both
sessions to the panel, which brings the total to 27. The supplement reports the
effect. We pseudonymise responses on arrival. Mean rater accuracy is $98.1\%$ on
Task A, $84.6\%$ on Task B and $89.6\%$ on Task C. Panel majorities are $100.0$,
$96.7$ and $91.7\%$, with Fleiss' $\kappa$ of $0.960$, $0.681$ and $0.820$.
Two-way cluster bootstrap intervals over raters and scenes stay well above the
random rates. On Task B the lower endpoint of $77.3\%$ clears the $43.4\%$
action-only ceiling for this subset. We call this a \emph{trained-human
reference}, never a \emph{human ceiling}.

Models and raters share all 120 Task-B questions, where every frontier
configuration scores between $41.7$ and $75.8\%$ against the panel's $84.6\%$.
For Tasks A and C the model subsets overlap the human questions on only 25 and
23 items, too few to compare. Raters find one Task-C class hardest. They reach
$74.4\%$ on occluded questions against $97.8\%$ out of view and $96.7\%$
visible. Three departures from the written protocol limit this reference, and
the supplement lists them. We exceeded the five-rater target and kept
every valid session, not five selected after seeing scores. No rater
followed the intended Task-B-first ordering, so that estimate may carry
familiarity from the other tasks. Every Task-A session and seven of nine Task-C
sessions missed one shared attention check. We treat this as an instrument
fault, not grounds for removing anyone.

\vspace{-4mm}
\paragraph{How to report results on \benchname.}
Report Task~B one turn at a time and Task~C one answer class at a time, and
treat questions from the same room as dependent. Compare each score against the random rate, that
turn's action-only ceiling, and the trained-human reference. A score above the
ceiling is necessary but not sufficient, because a system can reach it without
using the image. Do not tune on the held-out questions. The supplement states
the full protocol.

\vspace{-4mm}
\paragraph{Where models still have room to improve.}
The pooled score puts Task B's best configuration
at $83.6\%$, against a trained-human mean of $84.6\%$. When we read the score one
turn at a time, those two numbers stop matching. At $30^\circ$, $60^\circ$ and $120^\circ$ the
best model beats the panel by $6.9$, $8.6$ and $11.4$ percentage points, while at
$90^\circ$ and $180^\circ$ it trails by $24.5$ and $27.8$. Progress on
\benchname should therefore appear as higher scores at those two turns. A system that
raises its pooled score while leaving them at the action-only ceiling has not
improved at what the benchmark measures. Task C has room to improve only in its
occluded class. There the best model ($88.0\%$) already exceeds the panel
($74.4\%$), so we do not treat the human number as a bound either.
\section{Limitations}
\label{sec:limitations}

Every scene is simulator-rendered at one resolution and field of view, and
the only action a question states is an in-place turn. The benchmark has no
photorealism, no sensor noise, no pitch changes and no multi-step navigation.
Nothing here shows the results transfer to natural images or a robot.
Object categories follow the AI2-THOR asset library, so neither the objects nor
the layouts represent real interiors. Task~A is a control, carries no difficulty claim, and is provisional. The systems we
evaluated are not a random sample, so comparisons between them are
descriptive.

The ceiling in \cref{sec:floor} bounds only one shortcut: answering from the stated
turn with no image. A build that attains it has shown nothing about
wording, metadata, or a cue that some future model finds and we did not
anticipate. Learned attacks on the questions are a separate check. The supplement
states its protocol, fixed in advance. We do not claim the
questions are free of shortcuts in general.

The straight-ahead rule is an interpretation of the evidence, not an
established mechanism. Three tests converge on it: the answer-axis pattern, the
agreement with the no-image arm, and the failure of extra reasoning to help at
$90^\circ$ and $180^\circ$. We have not run the matched counterfactuals that
would settle it. Those would vary the stated turn while holding the picture
fixed. A model that behaved this way for another reason would produce the same
evidence.

The human reference comes from a small trained lab panel of nine raters per
task. It estimates trained task performance, not a bound on what people can do,
and \cref{sec:controls} lists three protocol deviations that limit it further.
Raters also lose accuracy at $90^\circ$ and $180^\circ$, so part of the
difficulty at those two turns belongs to the questions rather than to the
models. On the $120$ questions raters and models share, the panel tied or
disagreed with the simulator on four Task-B questions and on ten Task-C
questions. All ten Task-C cases are in the occluded class. Rater accuracy
without those questions rises from $84.6$ to $86.3\%$ on Task~B and from $89.6$
to $94.8\%$ on Task~C. The gap we report between raters and models is
therefore conservative. We changed no question and removed none, and we
collected no rater demographics, so we cannot say how representative it
is.
\section{Conclusion}
\label{sec:conclusion}

We introduced \benchname, a benchmark of $12{,}786$ held-out questions in
simulated rooms. It asks whether a vision--language model still knows
where objects are once the camera turns. A model must match an object across two
views, place it after a stated turn, and judge whether it is
visible, hidden, or out of view. The benchmark's contribution is how it is built. A question that states how far the camera turned can be answered
from that turn alone, with no image. We declare the camera geometry, so we
compute the highest score that shortcut can reach, turn by turn, before
any model runs. We build every turn to sit exactly there.

Ordinary answer balancing does not achieve this. An earlier version of our
questions passed every conventional check, yet a system that saw only the
stated turn scored $72.3\%$. Across $36$ systems, accuracy does not fall as the
turn grows. It drops sharply at $90^\circ$ and $180^\circ$, where
no frontier configuration scores above $50\%$ and most return the answer they
give with no image. Trained annotators find those two turns harder too,
but stay far above that no-image score.

A pooled score hides this. When a question names an action, the
score reachable from that action alone can be computed in advance and reported
beside the results.
\benchname, its derivation, checker and model responses are public.

\section*{Acknowledgments}
This work was supported by the National Science Foundation under award
\awardnumber. We thank the paid annotators of the San Antonio
Virtual Environments (SAVE) lab and the Vision and Immersive Realities Lab
(VIRLab) for the trained-human reference.

\appendix
\setcounter{table}{0}
\renewcommand{\thetable}{S\arabic{table}}
\renewcommand{\theHtable}{S\arabic{table}}
\twocolumn[{\centering\Large\bf Supplementary Material\par\vspace{1.5em}}]
\noindent
This document holds the material the main paper defers to the supplement: the
full tables behind its summary rows, the records that bound what the evidence
covers, and the datasheet. No number here is new. Every value comes from the
same reparsed result registry and candidate build audits that produce the main
paper's tables. One term recurs throughout. An \emph{action cell} is one stated
rotation size in one turn direction, so Task~B has ten of them.

\section{Benchmark composition}
\label{supp:composition}

\cref{tab:stats} gives the composition of each task, the diversity of its
held-out set, and the reference scores it is read against.

\begin{table}[t]
\centering
\setlength{\tabcolsep}{3.5pt}
\resizebox{\columnwidth}{!}{%
\begin{tabular}{@{}lccc@{}}
\toprule
 & \textbf{A: same} & \textbf{B: where after} & \textbf{C: still} \\
 & \textbf{object?} & \textbf{a turn?} & \textbf{visible?} \\
 & \small(control) & \small(primary) & \small(supporting) \\
\midrule
Held-out questions       & 5,838 & 1,098 & 5,850 \\
Development (public)     & 3,582 & 440 & 3,705 \\
Development (tuning)     & 3,722 & 592 & 3,720 \\
All questions            & 13,142 & 2,130 & 13,275 \\
\midrule
Rooms in the held-out set    & 3,119 & 736 & 1,334 \\
Object categories, held out  & 28 & 45 & 49 \\
Largest category's share     & 28\% & 5\% & 13\% \\
Held-out rooms seen before   & 0 & 0 & 0 \\
\midrule
Random guessing              & 50.0\% & 25.0\% & 33.3\% \\
Always the commonest answer  & 50.0\% & 31.7\% & 33.3\% \\
Action-only ceiling          & n/a & 45.90\% & n/a \\
Ceiling met in every cell    & n/a & yes (10/10) & n/a \\
\bottomrule
\end{tabular}}
\caption{Composition of \benchname, from the current build audits. Only Task~B
states an action, so only Task~B has an action-only ceiling. All ten of its turn
cells sit exactly on it (Table~1 of the main paper). Tasks A and C are balanced
by construction, so guessing at random and always giving the commonest answer
are their references. Section~5 of the main paper states what these questions
have not been tested for.}
\label{tab:stats}
\end{table}

\section{Task-B accuracy by action cell}
\label{supp:rotation}

\cref{tab:supp-taskb-rotation} is the full version of the profile in Figure~3
of the main paper. It reports every configuration and its assumed-ahead rate,
rather than the two the main text cites. Every configuration has both arms, so
no action cell is imputed.

\begin{table*}[t]
\centering
\scriptsize
\setlength{\tabcolsep}{4pt}
\begin{tabular}{@{}lrrrrr@{\hspace{7pt}}rr@{\hspace{7pt}}rr@{}}
\toprule
& \multicolumn{5}{c}{\textbf{Accuracy by rotation}}
& \multicolumn{2}{c}{\textbf{Assumed-ahead rule}}
& \multicolumn{2}{c}{\textbf{Same as no-image}} \\
\cmidrule(r){2-6}\cmidrule(lr){7-8}\cmidrule(l){9-10}
\textbf{Model} & $30^\circ$ & $60^\circ$ & $90^\circ$ & $120^\circ$ & $180^\circ$
& $90^\circ$ & $180^\circ$ & $90^\circ$ & $180^\circ$ \\
\midrule
Gemini 3 Flash & 100.0 & 99.3 & 40.6 & 98.9 & 33.9 & 92.7 & 100.0 & 95.8 & 100.0 \\
Gemini 3 Pro & 95.9 & 96.7 & 43.2 & 95.9 & 37.5 & 90.2 & 96.4 & 95.8 & 91.7 \\
Gemini 3 Pro (thinking) & 100.0 & 98.9 & 41.0 & 98.9 & 35.7 & 91.9 & 98.2 & 91.7 & 95.8 \\
Claude Fable 5 & 99.3 & 96.7 & 34.2 & 98.5 & 37.5 & 98.7 & 96.4 & 100.0 & 100.0 \\
GPT-5.6 Sol (thinking) & 97.0 & 91.9 & 44.0 & 94.8 & 42.9 & 88.0 & 91.1 & 91.7 & 91.7 \\
Claude Opus 5 & 95.6 & 97.0 & 34.6 & 97.0 & 33.9 & 98.7 & 100.0 & 95.8 & 100.0 \\
Claude Opus 5 (extended) & 95.6 & 97.8 & 34.2 & 97.0 & 33.9 & 99.1 & 100.0 & 100.0 & 100.0 \\
Claude Sonnet 5 & 93.3 & 77.8 & 49.6 & 92.9 & 35.7 & 81.6 & 98.2 & 91.7 & 100.0 \\
GPT-5.6 Sol & 89.6 & 80.7 & 44.9 & 91.4 & 50.0 & 88.0 & 82.1 & 91.7 & 79.2 \\
Gemini 3 Flash Lite & 77.4 & 52.6 & 33.3 & 50.0 & 33.9 & 100.0 & 100.0 & 100.0 & 100.0 \\
Claude Haiku 4.5 & 49.3 & 49.6 & 32.9 & 50.0 & 35.7 & 99.6 & 30.4 & 100.0 & 70.8 \\
GPT-5.1 & 48.5 & 46.3 & 27.4 & 46.6 & 30.4 & 67.5 & 58.9 & 83.3 & 50.0 \\
\midrule
\textbf{Mean} & \textbf{86.8} & \textbf{82.1} & \textbf{38.3} & \textbf{84.3} & \textbf{36.8} & \textbf{91.3} & \textbf{87.6} & \textbf{94.8} & \textbf{89.9} \\
Action-only ceiling & 50.4 & 50.4 & 33.3 & 50.0 & 35.7 & & & & \\
Feasible support $|S(z)|$ & 2 & 2 & 3 & 2 & 3 & & & & \\
\bottomrule
\end{tabular}
\caption{Task-B accuracy per action cell for all twelve frontier
configurations, the full version of the profile in Figure~3 of the main paper.
\textbf{Assumed-ahead rule} gives the percentage of answers matching
$\mathrm{zone}(\delta)$, the prediction from applying the stated turn to a
target assumed to lie straight ahead. \textbf{Same as no-image} gives the
percentage of main-arm answers byte-identical to the same model's no-image
answer on the shared 120-item subset, which every configuration now has. The
mean falls from 82.1--86.8\% at
$30^\circ$/$60^\circ$/$120^\circ$ to 38.3\% and 36.8\% at $90^\circ$ and
$180^\circ$, within 5.0 and 1.1 percentage points of the action-only ceiling, the score a
system that sees only the stated rotation and turn can already reach.}
\label{tab:supp-taskb-rotation}
\end{table*}

The assumed-ahead columns give the percentage of a model's answers that match
$\mathrm{zone}(\delta)$. That is the prediction from applying the stated turn
$\delta$ to a target assumed to lie straight ahead, rather than to the observed
bearing. That rule agrees with the gold label about 33\% of the time at
$90^\circ$ and $180^\circ$, and about 50\% of the time in the other three
cells. A model that follows it is therefore invisible at $30^\circ$, $60^\circ$
and $120^\circ$, and fails almost completely at the other two. Ten of twelve configurations
match it on at least 88\% of $90^\circ$ items.

\section{Complete model panel}
\label{supp:panel}

\cref{tab:supp-model-full} lists all 36 evaluated systems. Table~2 of the main
paper shows the twelve frontier configurations and four representative
open-weight systems. The twenty remaining open-weight models appear only here.
Both tables order models by Task-B accuracy.

\begin{table*}[t]
\centering
\scriptsize
\setlength{\tabcolsep}{3.0pt}
\begin{tabular}{@{}lrrr@{\hspace{8pt}}lrrr@{}}
\toprule
\textbf{Model} & \textbf{A} & \textbf{B} & \textbf{C} &
\textbf{Model} & \textbf{A} & \textbf{B} & \textbf{C} \\
\midrule
Gemini 3 Pro & 91.8 & $81.9^{\dagger}$ & $88.2^{\dagger}$ &
Qwen3-VL-8B & 92.2 & 41.3 & 63.5 \\
Gemini 3 Pro (thinking) & 91.4 & 83.6 & 88.0 &
SenseNova-SI-1.1-Qwen3-VL-8B & 88.8 & 36.9 & 64.2 \\
Gemini 3 Flash & 96.6 & 83.5 & 89.3 &
SenseNova-SI-1.3-Qwen3-VL-8B & 93.6 & 33.3 & 61.7 \\
Claude Fable 5 & 94.8 & 81.4 & 88.4 &
InternVL3-2B & 53.9 & 28.8 & 39.7 \\
GPT-5.6 Sol (thinking) & 93.2 & 81.1 & 88.0 &
SenseNova-SI-1.1-Qwen2.5-VL-3B & 50.0 & 27.9 & 30.8 \\
Claude Opus 5 (extended) & 95.1 & 80.2 & 84.3 &
InternVL3-8B & 79.2 & 26.9 & 60.9 \\
Claude Opus 5 & 91.6 & 80.1 & 83.2 &
LLaVA-OneVision-7B & 50.3 & 25.6 & 39.2 \\
Claude Sonnet 5 & 92.6 & 77.1 & 75.8 &
Idefics3-8B & 59.2 & 24.6 & 37.8 \\
GPT-5.6 Sol & 93.4 & 76.3 & 87.2 &
SenseNova-SI-1.1-Qwen2.5-VL-7B & 56.8 & 23.9 & 56.2 \\
InternVL3-38B & 96.1 & 65.1 & 65.2 &
Qwen2.5-VL-3B & 54.4 & 23.3 & 38.7 \\
InternVL3-78B & 91.9 & 56.1 & 63.6 &
EgoMind-7B & 59.6 & 21.9 & 33.4 \\
Gemini 3 Flash Lite & 96.2 & 53.0 & 67.3 &
SmolVLM-Instruct & 51.8 & 21.4 & 33.4 \\
Qwen3-VL-32B & 95.6 & 47.7 & 59.3 &
Molmo2-8B & 71.1 & 21.3 & 52.0 \\
Qwen2.5-VL-32B & 80.5 & 46.4 & 59.9 &
LLaVA-1.6-Mistral-7B & 49.3 & 21.2 & 33.3 \\
InternVL3-14B & 92.0 & 45.6 & 63.9 &
Qwen2-VL-2B & 50.3 & 19.1 & 32.9 \\
Qwen2.5-VL-72B & 85.7 & 45.6 & 61.8 &
Qwen2.5-VL-7B & 60.8 & 18.9 & 41.4 \\
Claude Haiku 4.5 & 71.2 & 45.4 & 38.8 &
Cosmos-Reason1-7B & 76.1 & 15.8 & 41.4 \\
GPT-5.1 & 90.8 & $42.0^{\dagger}$ & 73.1 &
Qwen2-VL-7B & 50.0 & 11.7 & 62.2 \\
\midrule
Nominal random & 50.0 & 25.0 & 33.3 &
Task-B action-only ceiling & -- & 45.9 & -- \\
\bottomrule
\end{tabular}
\caption{Complete model panel, all 36 evaluated systems, ordered by Task-B
accuracy. This is the full version of Table~2 in the main paper, which shows the
twelve frontier configurations and four representative open-weight systems.
Task A is scored on the frozen 1,192-item subset, Task B on the complete
1,098-item held-out pool, and Task C on the frozen 1,200-item subset, so every
model is scored on identical items. Parse failures count as incorrect.
$^{\dagger}$These three entries carry duplicate keys that disagree between
valid retries. Those questions count incorrect, matching Table~2. We never resolve a
conflict by keeping the completion that scores better.}
\label{tab:supp-model-full}
\end{table*}

We produce every entry by reparsing the stored raw completions with one
model-independent parser, rather than by trusting the parsed field each
provider wrote. That matters in at least one case. InternVL3-38B on Task C
moves from a stored $56.8\%$ to $65.2\%$ under the shared parser, the largest
single correction in the panel. Thirty-nine duplicate keys disagree between
valid retries, across three model-task pairs. We count those questions
incorrect, as we do parse failures, rather than keeping whichever completion
scores better. The artifact ships the prompt builder and the parser in one
file, \texttt{egoshift/model\_prompting.py}, together with the per-task prompt
manifest they read. Every response row records the SHA-256 of the prompt it was
given, so any score here can be traced to the exact text the model saw.

\cref{tab:supp-taskb-axis} decomposes every Task-B score into accuracy on
lateral gold, accuracy on sagittal gold, and the fraction of the model's own
answers that are lateral. The main paper cites four rows from this table.
The decomposition separates a model that is uncertain from one that has
adopted a fixed answer convention. A system that answers laterally on 99\% of
items cannot score above the lateral gold rate of 47.3\%, however good its
perception is. That is why eleven of 36 systems sit below the nominal 25\%
four-way rate without answering at random.

\begin{table*}[t]
\centering
\scriptsize
\setlength{\tabcolsep}{2.6pt}
\begin{tabular}{@{}lrrrr@{\hspace{7pt}}lrrrr@{}}
\toprule
\textbf{Model} & \textbf{Acc} & \textbf{Lat} & \textbf{Sag} & \textbf{\%Lat} &
\textbf{Model} & \textbf{Acc} & \textbf{Lat} & \textbf{Sag} & \textbf{\%Lat} \\
\midrule
Gemini 3 Pro (thinking) & 83.6 & 92.7 & 75.5 & 56.6 &
Qwen3-VL-8B & 41.3 & 68.0 & 17.4 & 78.9 \\
Gemini 3 Flash & 83.5 & 92.9 & 75.1 & 57.0 &
SenseNova-SI-1.1-Qwen3-VL-8B & 36.9 & 74.4 & 3.3 & 94.3 \\
Gemini 3 Pro & 81.9 & 90.8 & 73.9 & 56.3 &
SenseNova-SI-1.3-Qwen3-VL-8B & 33.3 & 70.5 & 0.0 & 99.6 \\
Claude Fable 5 & 81.4 & 92.7 & 71.3 & 58.8 &
InternVL3-2B & 28.8 & 22.7 & 34.2 & 27.5 \\
GPT-5.6 Sol (thinking) & 81.1 & 92.3 & 71.2 & 58.6 &
SenseNova-SI-1.1-Qwen2.5-VL-3B & 27.9 & 44.1 & 13.3 & 78.1 \\
Claude Opus 5 (extended) & 80.2 & 91.3 & 70.3 & 58.8 &
InternVL3-8B & 26.9 & 14.8 & 37.7 & 25.9 \\
Claude Opus 5 & 80.1 & 90.8 & 70.6 & 58.4 &
LLaVA-OneVision-7B & 25.6 & 47.4 & 6.0 & 92.2 \\
Claude Sonnet 5 & 77.1 & 91.7 & 64.1 & 61.7 &
Idefics3-8B & 24.6 & 13.3 & 34.7 & 18.7 \\
GPT-5.6 Sol & 76.3 & 91.5 & 62.7 & 62.8 &
SenseNova-SI-1.1-Qwen2.5-VL-7B & 23.9 & 29.9 & 18.5 & 78.7 \\
InternVL3-38B & 65.1 & 89.0 & 43.7 & 72.0 &
Qwen2.5-VL-3B & 23.3 & 48.4 & 0.9 & 98.2 \\
InternVL3-78B & 56.1 & 91.1 & 24.7 & 80.1 &
EgoMind-7B & 21.9 & 37.4 & 8.1 & 88.7 \\
Gemini 3 Flash Lite & 53.0 & 89.4 & 20.4 & 84.2 &
SmolVLM-Instruct & 21.4 & 11.0 & 30.7 & 47.0 \\
Qwen3-VL-32B & 47.7 & 91.1 & 8.8 & 91.4 &
Molmo2-8B & 21.3 & 1.5 & 39.0 & 1.6 \\
Qwen2.5-VL-32B & 46.4 & 97.5 & 0.7 & 99.3 &
LLaVA-1.6-Mistral-7B & 21.2 & 0.4 & 39.9 & 0.5 \\
InternVL3-14B & 45.6 & 82.1 & 13.0 & 84.2 &
Qwen2-VL-2B & 19.1 & 8.5 & 28.7 & 35.6 \\
Qwen2.5-VL-72B & 45.6 & 95.8 & 0.7 & 98.1 &
Qwen2.5-VL-7B & 18.9 & 37.4 & 2.4 & 96.9 \\
Claude Haiku 4.5 & 45.4 & 94.6 & 1.2 & 98.1 &
Cosmos-Reason1-7B & 15.8 & 22.2 & 10.0 & 84.1 \\
GPT-5.1 & 42.0 & 84.4 & 4.0 & 93.1 &
Qwen2-VL-7B & 11.7 & 23.7 & 1.0 & 98.5 \\
\bottomrule
\end{tabular}
\caption{Task-B answer-axis decomposition on the complete 1,098-item held-out
pool. \textbf{Acc} is overall accuracy. \textbf{Lat} and \textbf{Sag} are
accuracy on lateral (left/right) and sagittal (front/behind) gold.
\textbf{\%Lat} is the fraction of the model's own answers that are lateral,
against a gold lateral rate of 47.3\%. Models whose \%Lat departs far from 47.3 answer on one
axis regardless of the image: Qwen2.5-VL-32B and -72B answer laterally on 99.3\%
and 98.1\% of items and score 0.7\% on sagittal gold, while Molmo2-8B and
LLaVA-1.6-Mistral-7B answer laterally on 1.6\% and 0.5\%. A fixed answer axis
places eleven of 36 systems below the nominal 25\% four-way rate.}
\label{tab:supp-taskb-axis}
\end{table*}

\cref{tab:supp-taskc-class} gives the same per-class treatment to Task C. It
reports accuracy on visible, out-of-view and occluded gold over the frozen
1,200-item subset, whose class prior is exactly one third. The main paper
reports Task-C classes separately rather than pooled, and this table is that
report for the model side. It shows that the occluded class is where Task C
discriminates. The human panel behaves the same way, at 74.4\% on occluded
questions against roughly 97\% on the other two.

\begin{table*}[t]
\centering
\scriptsize
\setlength{\tabcolsep}{2.8pt}
\begin{tabular}{@{}lrrr@{\hspace{7pt}}lrrr@{}}
\toprule
\textbf{Model} & \textbf{Vis} & \textbf{OoV} & \textbf{Occ} &
\textbf{Model} & \textbf{Vis} & \textbf{OoV} & \textbf{Occ} \\
\midrule
Gemini 3 Flash & 99.5 & 97.0 & 71.5 &
SenseNova-SI-1.3-Qwen3-VL-8B & 69.5 & 100.0 & 15.5 \\
Claude Fable 5 & 97.0 & 80.2 & 88.0 &
InternVL3-8B & 81.2 & 97.5 & 4.0 \\
Gemini 3 Pro & 98.8 & 99.0 & 66.8 &
Qwen2.5-VL-32B & 65.8 & 99.0 & 15.0 \\
Gemini 3 Pro (thinking) & 98.8 & 98.8 & 66.5 &
Qwen3-VL-32B & 76.0 & 100.0 & 2.0 \\
GPT-5.6 Sol (thinking) & 98.5 & 92.8 & 72.8 &
SenseNova-SI-1.1-Qwen2.5-VL-7B & 62.2 & 93.8 & 12.8 \\
GPT-5.6 Sol & 98.2 & 96.0 & 67.2 &
Molmo2-8B & 56.2 & 99.8 & 0.0 \\
Claude Opus 5 (extended) & 98.8 & 91.2 & 63.0 &
Qwen2.5-VL-7B & 20.5 & 98.5 & 5.2 \\
Claude Opus 5 & 99.0 & 90.8 & 60.0 &
Cosmos-Reason1-7B & 1.0 & 86.5 & 36.8 \\
Claude Sonnet 5 & 94.2 & 96.5 & 36.5 &
InternVL3-2B & 41.0 & 75.8 & 2.2 \\
GPT-5.1 & 94.8 & 99.8 & 24.8 &
LLaVA-OneVision-7B & 68.0 & 11.8 & 38.0 \\
Gemini 3 Flash Lite & 99.0 & 100.0 & 3.0 &
Claude Haiku 4.5 & 13.2 & 99.5 & 3.5 \\
InternVL3-38B & 95.0 & 99.0 & 1.5 &
Qwen2.5-VL-3B & 34.2 & 3.8 & 78.0 \\
SenseNova-SI-1.1-Qwen3-VL-8B & 50.2 & 88.2 & 54.0 &
Idefics3-8B & 14.5 & 99.0 & 0.0 \\
InternVL3-14B & 86.0 & 97.2 & 8.5 &
SmolVLM-Instruct & 100.0 & 0.0 & 0.2 \\
InternVL3-78B & 91.0 & 98.8 & 1.0 &
EgoMind-7B & 0.0 & 100.0 & 0.2 \\
Qwen3-VL-8B & 54.2 & 97.0 & 39.2 &
LLaVA-1.6-Mistral-7B & 0.0 & 100.0 & 0.0 \\
Qwen2-VL-7B & 88.2 & 81.5 & 16.8 &
Qwen2-VL-2B & 96.2 & 2.5 & 0.0 \\
Qwen2.5-VL-72B & 80.8 & 99.8 & 5.0 &
SenseNova-SI-1.1-Qwen2.5-VL-3B & 88.5 & 0.0 & 3.8 \\
\bottomrule
\end{tabular}
\caption{Task-C accuracy per answer class (visible / out of view / occluded) on
the frozen 1,200-item subset, 400 items per class, ordered by mean per-class
accuracy. The occluded class is the discriminating stratum: only Claude Fable~5
exceeds 80\% on it while most open-weight systems sit below 20\%, scoring far
higher on the other two. Per-class values must be read jointly: a class-biased
responder scores high on its preferred class regardless of the image
(Qwen2.5-VL-3B reaches 78.0\% occluded while scoring 3.8\% out of view), and
several small models are near-degenerate single-class responders. This is the
same response-convention collapse the answer-axis decomposition exposes on
Task~B (\cref{tab:supp-taskb-axis}).}
\label{tab:supp-taskc-class}
\end{table*}

\cref{tab:supp-error-taxonomy} assigns every incorrect Task-B answer to one
category. The errors concentrate, and that concentration turns the failure
mode from a description into a finding. For the eight strongest frontier
configurations, between 86.9\% and
100.0\% of all errors are the single assumed-ahead substitution. The residual
category absorbs everything the two named modes do not explain. It stays at or
below 8.0\% for every frontier configuration except Gemini 3 Pro, whose
conflicting retries count as errors and land there, raising it to 13.1\%.

\begin{table}[t]
\centering
\scriptsize
\setlength{\tabcolsep}{3.2pt}
\begin{tabular}{@{}lrrrr@{}}
\toprule
\textbf{Model} & \textbf{Errors} & \textbf{Ahead} & \textbf{Axis} & \textbf{Resid.} \\
\midrule
\multicolumn{5}{@{}l}{\emph{Frontier}} \\
Gemini 3 Flash & 181 & 100.0 & 0.0 & 0.0 \\
Claude Fable 5 & 204 & 99.0 & 0.0 & 1.0 \\
Gemini 3 Pro (thinking) & 180 & 98.3 & 0.0 & 1.7 \\
Gemini 3 Pro & 199 & 86.9 & 0.0 & 13.1 \\
Claude Opus 5 (extended) & 217 & 97.2 & 0.0 & 2.8 \\
Claude Opus 5 & 218 & 96.8 & 0.0 & 3.2 \\
GPT-5.6 Sol (thinking) & 207 & 95.7 & 0.0 & 4.3 \\
GPT-5.6 Sol & 260 & 92.7 & 0.0 & 7.3 \\
Claude Sonnet 5 & 251 & 92.0 & 0.0 & 8.0 \\
Gemini 3 Flash Lite & 516 & 90.7 & 9.3 & 0.0 \\
Claude Haiku 4.5 & 600 & 73.2 & 26.7 & 0.2 \\
GPT-5.1 & 636 & 44.0 & 50.5 & 5.5 \\
\midrule
\textbf{Frontier pooled} & \textbf{3670} & \textbf{82.0} & \textbf{14.3} & \textbf{3.7} \\
\midrule
\multicolumn{5}{@{}l}{\emph{Open-weight}} \\
InternVL3-38B & 383 & 77.5 & 0.0 & 22.5 \\
Qwen2.5-VL-72B & 597 & 72.5 & 25.8 & 1.7 \\
Qwen2.5-VL-32B & 588 & 72.4 & 27.0 & 0.5 \\
Qwen3-VL-32B & 574 & 66.2 & 28.7 & 5.1 \\
InternVL3-78B & 482 & 55.2 & 31.1 & 13.7 \\
SenseNova-SI-1.3-Qwen3-VL-8B & 732 & 48.8 & 50.7 & 0.5 \\
Qwen3-VL-8B & 644 & 47.8 & 0.0 & 52.2 \\
SenseNova-SI-1.1-Qwen3-VL-8B & 693 & 47.3 & 46.3 & 6.3 \\
InternVL3-14B & 597 & 47.1 & 37.7 & 15.2 \\
SenseNova-SI-1.1-Qwen2.5-VL-7B & 836 & 26.9 & 0.0 & 73.1 \\
EgoMind-7B & 857 & 26.6 & 70.4 & 3.0 \\
LLaVA-OneVision-7B & 817 & 25.8 & 70.4 & 3.8 \\
Qwen2.5-VL-3B & 842 & 24.2 & 74.0 & 1.8 \\
SenseNova-SI-1.1-Qwen2.5-VL-3B & 792 & 21.3 & 0.0 & 78.7 \\
Qwen2.5-VL-7B & 890 & 17.9 & 82.1 & 0.0 \\
Cosmos-Reason1-7B & 925 & 14.1 & 78.4 & 7.6 \\
InternVL3-2B & 782 & 12.9 & 0.0 & 87.1 \\
SmolVLM-Instruct & 863 & 11.6 & 0.0 & 88.4 \\
Qwen2-VL-7B & 969 & 10.6 & 88.9 & 0.5 \\
Qwen2-VL-2B & 888 & 7.9 & 0.0 & 92.1 \\
InternVL3-8B & 803 & 7.6 & 0.0 & 92.4 \\
Idefics3-8B & 828 & 7.1 & 80.6 & 12.3 \\
LLaVA-1.6-Mistral-7B & 865 & 4.6 & 94.9 & 0.5 \\
Molmo2-8B & 864 & 3.4 & 95.5 & 1.2 \\
\midrule
\textbf{Open pooled} & \textbf{18111} & \textbf{27.4} & \textbf{44.0} & \textbf{28.5} \\
\bottomrule
\end{tabular}
\caption{Task-B error taxonomy on the complete 1,098-item held-out pool. Every
incorrect answer is assigned to exactly one category, in priority order.
\textbf{Ahead}: the answer equals $\mathrm{zone}(\delta)$, the zone from
applying the stated turn to a target assumed to lie straight ahead.
\textbf{Axis}: the model answers on one axis for more than 80\% of all items and
the error lies on that axis, a response convention rather than a geometric slip.
\textbf{Resid.}: everything else. Unparsed responses fall here and stay under
0.3\% for every model. Two named modes account for $96.3\%$ of frontier errors, and the
assumed-ahead rule alone for $82.0\%$. For the eight strongest configurations
that rule accounts for $86.9$--$100.0\%$. Questions with two conflicting valid responses
count as errors and fall in \textbf{Resid.} The proportions invert for small open-weight
systems, whose errors are dominated by answer-axis collapse.}
\label{tab:supp-error-taxonomy}
\end{table}

\cref{fig:qualitative} shows two items where the substitution is visible
directly. The two items are mirror images of one another, and the errors mirror too.
That is the clearest evidence that the effect is a property of how the models
answer rather than a sign convention in our geometry.

\section{Task-A provisional status}
\label{supp:taska}

The main paper reports Task A as a positive control and makes no release claim
for it. Three checks are still open, and we name them here.

An earlier Task-A pool linked full visibility in both views almost perfectly
with the \emph{different} label. The current candidate uses a selection meant
to remove that cue. It is balanced $50/50$ overall and within each recorded
object-type and construction group. A later continuous-caliper selection
produced a smaller and different question set. That set has not replaced the
current one, so the selection is not settled.

The current build also reuses $26{,}284$ frame files from its predecessor. We
compared three of them against a fresh render, so the render-equivalence audit
is a spot check. Task A stays provisional until the selection is fixed, a
learned probe over the public fields runs against it, and a wider
render-equivalence audit finishes. Tasks B and C are built and audited
independently, and no Task-A number enters a composite score.

\section{Trained-human reference}
\label{supp:human}

\looseness=-1  %
\cref{tab:human-results} gives per-task human accuracy with crossed
rater-by-scene bootstrap intervals and Fleiss' $\kappa$. Session counts differ
by task because authorized returns exceeded the five-rater target unevenly. We
retain all valid sessions rather than selecting five after observing scores.
We do not release per-rater or per-item results, because the response files
are the identifying records described in the main paper's human section.

\begin{table}[t]
\centering
\small
\setlength{\tabcolsep}{3.5pt}
\resizebox{\columnwidth}{!}{%
\begin{tabular}{@{}lrrrr@{}}
\toprule
& \textbf{Raters} & \textbf{Mean} & \textbf{95\% CI} & $\boldsymbol{\kappa}$ \\
\midrule
A: identity   & 9 & 98.1 & [96.2, 99.4] & 0.960 \\
B: direction  & 9 & 84.6 & [77.3, 91.1] & 0.681 \\
C: visibility & 9 & 89.6 & [83.6, 94.7] & 0.820 \\
\bottomrule
\end{tabular}}
\caption{Trained-human performance (\%) on 120 items per task. The number we
report is mean rater accuracy. Intervals are percentile intervals from a two-way
cluster bootstrap over raters and scenes, with 2,000 draws. It resamples both
the raters and the scenes, so neither a rater's habits nor a shared room counts
as independent evidence. \texttt{score\_human\_responses.py} generates the
intervals alongside the accuracies. Fleiss' $\kappa$ uses semantic answer
classes.}
\label{tab:human-results}
\end{table}

\paragraph{One rater returned Tasks~B and C after the freeze.}
The panel closed on 27 August 2026 with 25 sessions, nine for Task~A and eight
each for Tasks~B and C. One rater who had already completed Task~A returned
Tasks~B and C on 29 August, and we added both. Every task therefore has nine
raters. On the 25-session panel mean rater accuracy was $83.8\%$ on Task~B
and $90.3\%$ on Task~C, against $84.6\%$ and $89.6\%$ with the ninth rater
included. The added sessions raise Task~B by $0.8$ percentage points and lower
Task~C by $0.7$. Per-turn Task-B rater accuracy moves by at most $1.2$
percentage points, and the reported gap between models and raters at $90^\circ$
and $180^\circ$ widens by $1.2$ and $0.7$. We report the nine-rater panel
throughout. We retain the scored outputs for the 25-session panel so that both can be
checked.

\paragraph{Protocol deviations in full.}
Annotators returned twenty-seven complete sessions, nine for each task. Every
session carries 120 measured items, practice examples and three
instructed-response checks. Before scoring we verified the returned item
identifiers, the package identifier, the offered options and completeness
against the frozen package. No session failed the frozen two-of-three
instructed-response rule, and accuracy is never an exclusion criterion. We
exceeded the five-rater target after additional returns and kept every valid
session, rather than selecting five after their scores were visible. None of the
nine raters with timestamped histories completed Task B first, against an
intended B-first ordering. The Task-B estimate is therefore a trained-panel
result that may carry cross-task familiarity, not a first-exposure estimate. We
replaced one withdrawn Task-B session on the same items. The withdrawn file is
unused, and we do not count the replacement as an additional participant. All nine
Task-A sessions missed the same instructed-response item, and seven of nine
Task-C sessions missed the same one. In both cases the prompt, the offered
options and the key agree. We therefore record these as instrument failures,
not as grounds for removing raters who meet the frozen rule. These deviations bound the scope of
the reference and alter no item response or benchmark label. This cohort
estimates trained task performance. It is not an item-adjudication study, and we
removed or edited no item on the basis of these responses.

\section{Reporting protocol}
\label{supp:protocol}

Section~4.2 of the main paper states the protocol, and we follow it throughout
its Section~4. Three reasons behind those rules did not fit there. A pooled number
averages groups whose answer sets differ in size, so it can move in the
opposite direction to the underlying ability. The release ships room
identifiers, so a reader can treat questions from the same room as dependent. A system tuned against held-out feedback falls outside the
exposure accounting in Section~3.4 of the main paper. The ban on tuning keeps
that accounting meaningful.

\section{Benchmark comparison}
\label{supp:related}

\looseness=-1  %
\cref{tab:benchmarks} tabulates the closest prior and concurrent work along the
dimensions on which \benchname could be confused with it. The table is
positioning, not a claim of superiority. \benchname introduces no new spatial
task category, and several of these benchmarks precede it on viewpoint
updating, occlusion, human references, blind baselines and embodied
correlation.

\begin{table}[t]
\centering
\setlength{\tabcolsep}{3pt}
\resizebox{\columnwidth}{!}{%
\begin{tabular}{@{}lll@{}}
\toprule
Work & Closest overlap with \benchname & Evaluation emphasis \\
\midrule
SCOPE \cite{kim2026scope}
  & updating and occlusion, 8 views
  & consistency; blind and human refs \\
PCSR \cite{chen2026pcsr}
  & turning in place; limited view
  & eight perspective tasks \\
CVT \cite{vellamcheti2026cvt}
  & target view withheld
  & angle and cycle consistency \\
MMSI / MindCube \cite{yang2025mmsi,yin2025mindcube}
  & spatial models across views
  & multi-image; blind and human refs \\
ReasonMatch / CVS \cite{zhong2026reasonmatch,liu2026cvsbench}
  & wide-baseline correspondence
  & matching, grounding, viewpoint ID \\
TriView \cite{chen2026triview}
  & identity and occlusion, 3 views
  & complexity scaling; failure modes \\
Unreal3DSpace \cite{ma2026unrealspace}
  & exact synthetic supervision
  & distribution shift diagnosis \\
TsT / IBP \cite{tst2025trainontest}
  & shortcuts needing no image
  & learned attacks; iterative pruning \\
\midrule
\textbf{\benchname (ours)}
  & \textbf{direction after a stated turn}
  & \textbf{a computed, enforced ceiling} \\
\bottomrule
\end{tabular}}
\caption{The closest benchmarks, and how \benchname differs. It introduces no
new spatial task category, and several of these precede it on viewpoint
updating, occlusion, human references and blind controls. The new part is the
construction. For each stated turn we compute the highest score a system can
reach from that turn alone, and we require the built questions to match it.
Shortcuts that use anything else are a separate check, described in Section~5
of the main paper. TsT is the Test-set Stress-Test and IBP the Iterative Bias
Pruning.}
\label{tab:benchmarks}
\end{table}

\section{Compute and cost}
\label{supp:compute}

Evaluation ran in two halves. The twelve paid API configurations consumed
$50.7$M input and $15.4$M output tokens over $47{,}010$ recorded calls. That
cost about \$363 at the providers' published list prices on the dates of the
runs. The no-image control arms account for under \$10 of it, because they
carry no image tokens. Paid Task-A and Task-C runs use the frozen $1{,}192$-
and $1{,}200$-item subsets rather than the full pools, which keeps the paid
half at this scale. The open-weight half ran locally on NVIDIA L40S GPUs, across 24 open-weight
checkpoints from 2B to 78B parameters. Those runs cover the full Task-A
($5{,}838$) and Task-B ($1{,}098$) sets, the shared Task-C subset and the
control arms. They produced $226{,}175$ of the $273{,}894$ recorded response
rows. Running the full Task-A pool locally costs only GPU time, so we did, but
no reported number uses it. We score every Task-A number in this paper on the
frozen $1{,}192$-item subset that every model shares, so open-weight and paid
systems are compared on identical items.
Scene generation, mask replay and the candidate build are separate from
evaluation and dominated by AI2-THOR CloudRendering rather than by model
inference. The paid panel is the only part of this work that costs money to reproduce.
The audits, the construction and the open-weight panel need time and GPUs but
no API budget.

The raised reasoning setting does spend more compute, which is why its flat
Task-B result carries weight. GPT-5.6 Sol spends $107$ output tokens per
question by default and $161$ at high effort, for a two-token answer.

\section{Datasheet}
\label{supp:datasheet}

We follow the structure of \citet{gebru2021datasheets}. Answers describe the
candidate released under the DOI below.

\vspace{-4mm}
\paragraph{Motivation.}
We built \benchname to measure whether a vision--language model updates the
direction, identity and visibility of a remembered object after a controlled
change in camera pose. We also built it to do so with a construction procedure
that bounds a stated image-free shortcut before any model runs. The authors
created it as academic research. No external body commissioned it
and no funder had any role in its design or in what we report.

\vspace{-4mm}
\paragraph{Composition.}
Instances are multiple-choice items built from rendered indoor scenes. Task~A
holds $13{,}142$ cross-view identity items, Task~B $2{,}130$ direction items and
Task~C $13{,}275$ visibility items, split into held-out, public development and
tuning portions. Each item carries one or two $640{\times}480$ frames, a
question and an answer set. A private record holds the camera poses, object
identifiers, instance masks and the geometry that determines the label. Task-B
frames share one camera pose per item and differ only in heading. The Task-A and
Task-C cameras also translate: they stay between $0.90$ and $0.94$ metres high,
and for Task~A within $8^\circ$ of level. For Task~C we record the occluding
object by name and depth. Frames
are synthetic renderings of furnished interiors and contain no people, no faces
and no personal information. Labels come from simulator state, and we check them by
replay rather than by annotation, so there is no label noise of the kind that
human labelling introduces. The automated checks cannot certify whether an item
is clear to a human viewer, which is why the trained panel and the item review
exist. Items are not independent, because several can share a physical scene.
That is why every interval we report clusters on scenes.

\vspace{-4mm}
\paragraph{Collection process.}
Scenes come from ProcTHOR-10k via the \texttt{prior} package and are rendered
with AI2-THOR CloudRendering \cite{kolve2017ai2thor,deitke2022procthor}. We sample camera
poses from the declared range of starting directions. We choose a target whose
category has exactly one instance visible above a $30$-pixel threshold. The answer follows from the post-action geometry, and we verify it
against exact instance masks. We scraped nothing and used no third-party
annotation service. Data collection for the model panel ran in August
2026. Human sessions ran between 24 and 27 August 2026, and the panel was frozen
at the end of that window.

\vspace{-4mm}
\paragraph{Preprocessing, cleaning and labelling.}
We discard items that fail the coverage, visible-pixel, boundary-margin or
edge-clipping checks, rather than repairing them. A Task-B candidate must hold at least $2{,}500$ visible target pixels and keep
its full target box $15^\circ$ from a post-turn answer boundary. Where source
silhouette coverage is defined, it must also reach $0.80$. Task C uses its per-class conditions and a
$300$-pixel threshold. We fingerprint scene identifiers so that renamed or
duplicated scenes collapse to one physical component before splitting, and we
assign split roles per component. We keep both the retained items and the audit
reports that certify them. We do not keep the raw frames from discarded
candidates.

\vspace{-4mm}
\paragraph{Uses.}
The intended use is evaluation of spatial updating in vision--language models,
including the per-cell reporting this paper argues for. The construction tools
are reusable for building other action-conditioned benchmarks with a stated
shortcut. Do not use \benchname as training data for models that will later be evaluated
on it. Do not read it as evidence about photorealistic imagery, real sensors or
embodied deployment, none of which it contains. Task~A is a positive control
and carries no difficulty claim, so a score on Task~A alone means little.

\vspace{-4mm}
\paragraph{Distribution.}
The artifact is public and reachable without contacting the
authors. A citable, versioned snapshot is archived under DOI
\texttt{10.5281/zenodo.23440746}, and the working repository is at
\artifacturl. It contains the questions for every split, the development-split
answers, a seeded frame sample, the scoring and audit tools, the build reports, the
exposure ledger and the raw per-item model completions. We withhold the held-out
\emph{answers}, as is usual for a benchmark with a held-out split. We
distribute the held-out items themselves, so any system can be run on them.
Our annotations and
audit outputs go out under CC-BY-4.0, and we redistribute the rendered frames
under the upstream Apache-2.0 terms, with attribution and NOTICE preserved. That
redistribution rests on an asset audit. We checked all $9{,}838$ staged houses.
The $1{,}465$ distinct object assets in them are all AI2-THOR library assets,
with no external asset identifiers. The artifact
carries Croissant metadata conforming to version 1.0, including the nine
Responsible AI fields. Human response files are in no artifact and are not
released.

\vspace{-4mm}
\paragraph{Maintenance.}
The authors maintain the benchmark. Any change to items, gold labels or prompts
produces a new candidate identifier and invalidates results tied to the previous
one. Scores are therefore comparable only within a candidate. Errata and superseded
candidates are recorded rather than silently replaced. The repository's issue
tracker takes error reports, and we publish errata there.

\vspace{-4mm}
\paragraph{Broader impact.}
The intended effect is better-calibrated reporting of spatial reasoning. A score
on \benchname does not license a safety claim about a system operating in a real
environment. We motivate the work with robots and headsets only to say why the
ability matters. The scenes are synthetic interiors from one asset library, and they do not
represent real homes. A system tuned to score well here may still fail in a
real room. The rendered frames contain no people and no
personal information.

\section{Frozen protocols for checks that have not run}
\label{supp:protocols}

The main paper says the learned attacks are a separate check whose protocol
was fixed in advance. That protocol, and the protocols for the other checks we
have not yet run, are stated here so that the eventual results cannot be shaped
by the outcome.

\paragraph{Residual-shortcut battery.}
We fix the attack family before evaluation. It runs with scene-grouped
cross-validation, so a classifier cannot succeed by memorising a room that
appears on both sides of a fold. The family covers global and action-cell
majority rules, n-gram and logistic models over the full public text, and a
random forest over public metadata fields. It also covers a TsT-style full-text
learner \cite{tst2025trainontest}, option-order and identifier probes, and a
zero-shot blind model given every public field but no image. The decision rule
is one-sided. The gate fails when the upper 95\% scene-cluster confidence bound
of the strongest attack exceeds the structural target by more than three
percentage points. We fix that margin before evaluation, so nobody can
reinterpret the bound once its value is known. Until this battery runs we call
no question set clean, and we restrict shortcut claims to the declared
action-cell predictor that the structural target does bound.

\paragraph{Presentation controls.}
Matched conditions compare real-image, no-image, blank, gray, noise,
single-view, option-order, free-response, encoding and motion presentations. We
report a paired effect and a cluster-aware interval for every one, including
those that go against us. The no-image and single-view conditions have run, and
the main paper reports them. The remaining conditions have not run. We hold the
reporting language to the statistics available. A non-significant $p$-value is
not evidence of equivalence. A claim that a manipulation had no meaningful
effect therefore needs the paired interval to fall inside the frozen
$\pm3$-percentage-point region, under a Holm correction within the presentation
family.

\paragraph{Action-necessity counterfactuals.}
Matched items vary only the stated action across correct, absent, sign-flipped,
wrong-magnitude, irrelevant-action, and post-action-view conditions, holding
the image and target fixed. This is the test that would confirm or refute the
assumed-bearing account in the main paper. A model that applies the stated
rotation to an assumed straight-ahead bearing should track the sign-flipped and
wrong-magnitude conditions exactly, and should stay insensitive to the image. A
model that updates the observed bearing should not. Because these have
not run, the main paper marks the account as an interpretation of the evidence
rather than an established mechanism. These conditions establish whether
performance depends on the action as stated. They would not establish that a
single latent ability produces every error, and we will not word them that
way.

\paragraph{Preregistration and traceability.}
We content-hash and register the hypotheses, exclusion rules, cluster units,
multiplicity families and equivalence margins before we inspect any
sealed-split outcome. Every reported row comes from raw predictions tied to the
candidate manifest, the prompt and parser hashes, the scorer and the
statistical code. A number in either document therefore traces to the bytes
that produced it. We exclude results from mixed or superseded builds, which is
why the $72.3\%$ leak and the invalidated $494/1{,}140$ seed appear as
construction history rather than as measurements.


{
    \small
\begin{thebibliography}{44}
\providecommand{\natexlab}[1]{#1}
\providecommand{\url}[1]{\texttt{#1}}
\expandafter\ifx\csname urlstyle\endcsname\relax
  \providecommand{\doi}[1]{doi: #1}\else
  \providecommand{\doi}{doi: \begingroup \urlstyle{rm}\Url}\fi

\bibitem[Agrawal et~al.(2018)Agrawal, Batra, Parikh, and Kembhavi]{agrawal2018dont}
Aishwarya Agrawal, Dhruv Batra, Devi Parikh, and Aniruddha Kembhavi.
\newblock Don't just assume; look and answer: Overcoming priors for visual question answering.
\newblock In \emph{Proceedings of the IEEE/CVF Conference on Computer Vision and Pattern Recognition (CVPR)}, pages 4971--4980, 2018.

\bibitem[Beyer et~al.(2020)Beyer, H{\'e}naff, Kolesnikov, Zhai, and van~den Oord]{beyer2020imagenet}
Lucas Beyer, Olivier~J. H{\'e}naff, Alexander Kolesnikov, Xiaohua Zhai, and A{\"a}ron van~den Oord.
\newblock Are we done with {ImageNet}?
\newblock \emph{arXiv preprint arXiv:2006.07159}, 2020.

\bibitem[Brown et~al.(2025)Brown, Yang, Yang, Fergus, and Xie]{tst2025trainontest}
Ellis Brown, Jihan Yang, Shusheng Yang, Rob Fergus, and Saining Xie.
\newblock Benchmark designers should ``train on the test set'' to expose exploitable non-visual shortcuts, 2025.
\newblock arXiv:2511.04655.

\bibitem[Chen et~al.(2026{\natexlab{a}})Chen, Wong, Li, Patras, and Zheng]{chen2026pcsr}
Yuangong Chen, Wai~Keung Wong, Jiaxing Li, Ioannis Patras, and Xu Zheng.
\newblock Beyond localization: A comprehensive benchmark of perspective-conditioned spatial reasoning in {MLLMs} from omnidirectional images, 2026{\natexlab{a}}.
\newblock arXiv:2605.12413.

\bibitem[Chen and Guo(2026)]{chen2026triview}
Yu-Yang Chen and Lan-Zhe Guo.
\newblock {TriViewBench}: Controlled complexity scaling for multi-view structural reasoning in {MLLMs}, 2026.
\newblock arXiv:2606.26029.

\bibitem[Chen et~al.(2026{\natexlab{b}})Chen, Zhang, Yu, Luo, Sun, Pan, An, Feng, Pei, Cai, and Huang]{chen2026think3d}
Zhangquan Chen, Manyuan Zhang, Xinlei Yu, Xufang Luo, Mingze Sun, Zihao Pan, Xiang An, Yan Feng, Peng Pei, Xunliang Cai, and Ruqi Huang.
\newblock Think with {3D}: Geometric imagination grounded spatial reasoning from limited views.
\newblock In \emph{Proceedings of the IEEE/CVF Conference on Computer Vision and Pattern Recognition (CVPR)}, pages 2613--2624, 2026{\natexlab{b}}.

\bibitem[Deitke et~al.(2022)Deitke, VanderBilt, Herrasti, Weihs, Ehsani, Salvador, Han, Kolve, Kembhavi, and Mottaghi]{deitke2022procthor}
Matt Deitke, Eli VanderBilt, Alvaro Herrasti, Luca Weihs, Kiana Ehsani, Jordi Salvador, Winson Han, Eric Kolve, Aniruddha Kembhavi, and Roozbeh Mottaghi.
\newblock {ProcTHOR}: Large-scale embodied {AI} using procedural generation.
\newblock In \emph{Advances in Neural Information Processing Systems (NeurIPS)}, pages 5982--5994, 2022.

\bibitem[Gebru et~al.(2021)Gebru, Morgenstern, Vecchione, Vaughan, Wallach, Daum{\'e}~III, and Crawford]{gebru2021datasheets}
Timnit Gebru, Jamie Morgenstern, Briana Vecchione, Jennifer~Wortman Vaughan, Hanna Wallach, Hal Daum{\'e}~III, and Kate Crawford.
\newblock Datasheets for datasets.
\newblock \emph{Communications of the ACM}, 64\penalty0 (12):\penalty0 86--92, 2021.

\bibitem[Geirhos et~al.(2020)Geirhos, Jacobsen, Michaelis, Zemel, Brendel, Bethge, and Wichmann]{geirhos2020shortcut}
Robert Geirhos, J{\"o}rn-Henrik Jacobsen, Claudio Michaelis, Richard Zemel, Wieland Brendel, Matthias Bethge, and Felix~A. Wichmann.
\newblock Shortcut learning in deep neural networks.
\newblock \emph{Nature Machine Intelligence}, 2\penalty0 (11):\penalty0 665--673, 2020.

\bibitem[Goyal et~al.(2017)Goyal, Khot, Summers-Stay, Batra, and Parikh]{goyal2017vqav2}
Yash Goyal, Tejas Khot, Douglas Summers-Stay, Dhruv Batra, and Devi Parikh.
\newblock Making the {V} in {VQA} matter: Elevating the role of image understanding in visual question answering.
\newblock In \emph{Proceedings of the IEEE Conference on Computer Vision and Pattern Recognition (CVPR)}, pages 6325--6334, 2017.

\bibitem[Gurari et~al.(2018)Gurari, Li, Stangl, Guo, Lin, Grauman, Luo, and Bigham]{gurari2018vizwiz}
Danna Gurari, Qing Li, Abigale~J. Stangl, Anhong Guo, Chi Lin, Kristen Grauman, Jiebo Luo, and Jeffrey~P. Bigham.
\newblock {VizWiz} grand challenge: Answering visual questions from blind people.
\newblock In \emph{Proceedings of the IEEE/CVF Conference on Computer Vision and Pattern Recognition (CVPR)}, pages 3608--3617, 2018.

\bibitem[Gururangan et~al.(2018)Gururangan, Swayamdipta, Levy, Schwartz, Bowman, and Smith]{gururangan2018annotation}
Suchin Gururangan, Swabha Swayamdipta, Omer Levy, Roy Schwartz, Samuel~R. Bowman, and Noah~A. Smith.
\newblock Annotation artifacts in natural language inference data.
\newblock In \emph{Proceedings of NAACL-HLT 2018, Volume 2 (Short Papers)}, pages 107--112, 2018.

\bibitem[Hudson and Manning(2019)]{hudson2019gqa}
Drew~A. Hudson and Christopher~D. Manning.
\newblock {GQA}: A new dataset for real-world visual reasoning and compositional question answering.
\newblock In \emph{Proceedings of the IEEE/CVF Conference on Computer Vision and Pattern Recognition (CVPR)}, pages 6693--6702, 2019.

\bibitem[Jeong et~al.(2026)Jeong, Song, Lee, Kim, Kim, Lee, Shin, Kim, Hahm, Jin, Choi, and Lee]{jeong2026xvr}
Suchae Jeong, Jaehwi Song, Haeone Lee, Hanna Kim, Jian Kim, Dongjun Lee, Dong~Kyu Shin, Changyeon Kim, Dongyoon Hahm, Woogyeol Jin, Juheon Choi, and Kimin Lee.
\newblock Learning multi-view spatial reasoning from cross-view relations.
\newblock In \emph{Proceedings of the IEEE/CVF Conference on Computer Vision and Pattern Recognition (CVPR)}, pages 2570--2581, 2026.

\bibitem[Jia et~al.(2026)Jia, Qi, Zhang, Zhang, Yu, He, Wang, and Yi]{jia2026omnispatial}
Mengdi Jia, Zekun Qi, Shaochen Zhang, Wenyao Zhang, Xinqiang Yu, Jiawei He, He Wang, and Li Yi.
\newblock {OmniSpatial}: Towards comprehensive spatial reasoning benchmark for vision language models.
\newblock In \emph{International Conference on Learning Representations (ICLR)}, 2026.

\bibitem[Johnson et~al.(2017)Johnson, Hariharan, van~der Maaten, Fei-Fei, Zitnick, and Girshick]{johnson2017clevr}
Justin Johnson, Bharath Hariharan, Laurens van~der Maaten, Li Fei-Fei, C.~Lawrence Zitnick, and Ross Girshick.
\newblock {CLEVR}: A diagnostic dataset for compositional language and elementary visual reasoning.
\newblock In \emph{Proceedings of the IEEE Conference on Computer Vision and Pattern Recognition (CVPR)}, pages 1988--1997, 2017.

\bibitem[Kamath et~al.(2023)Kamath, Hessel, and Chang]{kamath2023whatsup}
Amita Kamath, Jack Hessel, and Kai-Wei Chang.
\newblock What's ``up'' with vision-language models? investigating their struggle with spatial reasoning.
\newblock In \emph{Proceedings of the 2023 Conference on Empirical Methods in Natural Language Processing (EMNLP)}, pages 9161--9175, 2023.

\bibitem[Kim et~al.(2026)Kim, Kim, Jeong, and Cho]{kim2026scope}
Yoonji Kim, Jieun Kim, Yujin Jeong, and Sung-Bae Cho.
\newblock Diagnosing spatial consistency across perspectives and viewpoints in large vision-language models.
\newblock In \emph{Proceedings of the 64th Annual Meeting of the Association for Computational Linguistics (Volume 1: Long Papers)}, pages 32803--32827, 2026.

\bibitem[Kolve et~al.(2017)Kolve, Mottaghi, Han, VanderBilt, Weihs, Herrasti, Deitke, Ehsani, Gordon, Zhu, Kembhavi, Gupta, and Farhadi]{kolve2017ai2thor}
Eric Kolve, Roozbeh Mottaghi, Winson Han, Eli VanderBilt, Luca Weihs, Alvaro Herrasti, Matt Deitke, Kiana Ehsani, Daniel Gordon, Yuke Zhu, Aniruddha Kembhavi, Abhinav Gupta, and Ali Farhadi.
\newblock {AI2-THOR}: An interactive {3D} environment for visual {AI}.
\newblock \emph{arXiv preprint arXiv:1712.05474}, 2017.

\bibitem[Le~Bras et~al.(2020)Le~Bras, Swayamdipta, Bhagavatula, Zellers, Peters, Sabharwal, and Choi]{lebras2020adversarial}
Ronan Le~Bras, Swabha Swayamdipta, Chandra Bhagavatula, Rowan Zellers, Matthew~E. Peters, Ashish Sabharwal, and Yejin Choi.
\newblock Adversarial filters of dataset biases.
\newblock In \emph{Proceedings of the 37th International Conference on Machine Learning (ICML)}, pages 1078--1088, 2020.

\bibitem[Li et~al.(2025)Li, Li, Wang, Yan, Zhang, Chen, Hou, Jiang, Zhang, Shen, Lu, and Zhuang]{li2025viewspatial}
Dingming Li, Hongxing Li, Zixuan Wang, Yuchen Yan, Hang Zhang, Siqi Chen, Guiyang Hou, Shengpei Jiang, Wenqi Zhang, Yongliang Shen, Weiming Lu, and Yueting Zhuang.
\newblock {ViewSpatial-Bench}: Evaluating multi-perspective spatial localization in vision-language models, 2025.
\newblock arXiv:2505.21500.

\bibitem[Li et~al.(2026)Li, Ma, Li, Li, Rong, Xu, Zhang, Zhao, and Huang]{li2026starr1}
Zongzhao Li, Zongyang Ma, Mingze Li, Songyou Li, Yu Rong, Tingyang Xu, Ziqi Zhang, Deli Zhao, and Wenbing Huang.
\newblock {STAR-R1}: Multi-view spatial {TrAnsformation} reasoning by reinforcing multimodal {LLMs}.
\newblock In \emph{Proceedings of the IEEE/CVF Conference on Computer Vision and Pattern Recognition (CVPR)}, pages 12041--12051, 2026.

\bibitem[Liu et~al.(2023)Liu, Emerson, and Collier]{liu2023vsr}
Fangyu Liu, Guy Emerson, and Nigel Collier.
\newblock Visual spatial reasoning.
\newblock \emph{Transactions of the Association for Computational Linguistics}, 11:\penalty0 635--651, 2023.

\bibitem[Liu et~al.(2026)Liu, Zhang, Xue, Li, Fu, and Cao]{liu2026cvsbench}
Ruixun Liu, Lingyu Zhang, Lanxuan Xue, Kaiyu Li, Bowen Fu, and Xiangyong Cao.
\newblock {CVSBench}: A comprehensive benchmark for cross-view spatial reasoning and dreaming, 2026.
\newblock arXiv:2606.22476.

\bibitem[Ma et~al.(2025)Ma, Chen, Zhang, Chou, Chen, de~Melo, and Yuille]{ma2025_3dsrbench}
Wufei Ma, Haoyu Chen, Guofeng Zhang, Yu-Cheng Chou, Jieneng Chen, Celso~M. de Melo, and Alan Yuille.
\newblock {3DSRBench}: A comprehensive {3D} spatial reasoning benchmark.
\newblock In \emph{Proceedings of the IEEE/CVF International Conference on Computer Vision (ICCV)}, pages 6924--6934, 2025.

\bibitem[Ma et~al.(2026)Ma, Cen, Shen, Lee, Begiristain, Zhuang, Peng, Yu, Song, Qi, Shu, Kortylewski, and Yuille]{ma2026unrealspace}
Wufei Ma, Sky Cen, Jianzhi Shen, Rex Lee, Le{\'o}n Begiristain, Yan Zhuang, Jiawei Peng, Zhifei Yu, Tianao Song, Xinyuan Qi, Tianmin Shu, Adam Kortylewski, and Alan Yuille.
\newblock {UnrealSpace}: Analyzing spatial understanding and reasoning in controllable simulation.
\newblock In \emph{Proceedings of the IEEE/CVF Conference on Computer Vision and Pattern Recognition (CVPR) Findings}, pages 9716--9725, 2026.

\bibitem[Northcutt et~al.(2021)Northcutt, Athalye, and Mueller]{northcutt2021labelerrors}
Curtis~G. Northcutt, Anish Athalye, and Jonas Mueller.
\newblock Pervasive label errors in test sets destabilize machine learning benchmarks.
\newblock In \emph{Proceedings of the NeurIPS Track on Datasets and Benchmarks}, 2021.

\bibitem[Ray et~al.(2025)Ray, Duan, Brown, Tan, Bashkirova, Hendrix, Ehsani, Kembhavi, Plummer, Krishna, Zeng, and Saenko]{ray2025sat}
Arijit Ray, Jiafei Duan, Ellis Brown, Reuben Tan, Dina Bashkirova, Rose Hendrix, Kiana Ehsani, Aniruddha Kembhavi, Bryan~A. Plummer, Ranjay Krishna, Kuo-Hao Zeng, and Kate Saenko.
\newblock {SAT}: Dynamic spatial aptitude training for multimodal language models.
\newblock In \emph{Conference on Language Modeling (COLM)}, 2025.

\bibitem[Recht et~al.(2019)Recht, Roelofs, Schmidt, and Shankar]{recht2019imagenet}
Benjamin Recht, Rebecca Roelofs, Ludwig Schmidt, and Vaishaal Shankar.
\newblock Do {ImageNet} classifiers generalize to {ImageNet}?
\newblock In \emph{Proceedings of the 36th International Conference on Machine Learning (ICML)}, pages 5389--5400, 2019.

\bibitem[Shah et~al.(2026)Shah, Sharan, Goel, Pasula, Hebbalae, Choi, and Chinchali]{shah2026crossview}
Sahil Shah, S.~P. Sharan, Harsh Goel, Manvik Pasula, Adithya Hebbalae, Minkyu Choi, and Sandeep~P. Chinchali.
\newblock Crossview: Can vision-language models reason across cameras?
\newblock \emph{arXiv preprint arXiv:2608.15539}, 2026.

\bibitem[Vellamcheti et~al.(2026)Vellamcheti, Kothapalli, Bhowmick, and Aakur]{vellamcheti2026cvt}
Shanmukha Vellamcheti, Uday~Kiran Kothapalli, Disharee Bhowmick, and Sathyanarayanan~N. Aakur.
\newblock {CVT-Bench}: Probing spatial-state integrity through counterfactual viewpoint transformations.
\newblock \emph{arXiv preprint arXiv:2603.21114}, 2026.
\newblock Version 2, 14 August 2026.

\bibitem[Wang et~al.(2026{\natexlab{a}})Wang, Yin, Zhang, Zhang, Wang, Wang, Zhang, Chandrasegaran, Liu, Krishna, Xie, Wu, Fei-Fei, and Li]{yin2025mindcube}
Qineng Wang, Baiqiao Yin, Pingyue Zhang, Jianshu Zhang, Kangrui Wang, Zihan Wang, Jieyu Zhang, Keshigeyan Chandrasegaran, Han Liu, Ranjay Krishna, Saining Xie, Jiajun Wu, Li Fei-Fei, and Manling Li.
\newblock {MindCube}: Spatial mental modeling from limited views.
\newblock In \emph{ICLR}, 2026{\natexlab{a}}.
\newblock arXiv:2506.21458.

\bibitem[Wang et~al.(2025)Wang, Tan, Zhu, Yang, Yang, Wang, Kolobov, Gao, and Gong]{wang2025site}
Wenqi Wang, Reuben Tan, Pengyue Zhu, Jianwei Yang, Zhengyuan Yang, Lijuan Wang, Andrey Kolobov, Jianfeng Gao, and Boqing Gong.
\newblock {SITE}: towards spatial intelligence thorough evaluation.
\newblock In \emph{Proceedings of the IEEE/CVF International Conference on Computer Vision (ICCV)}, 2025.

\bibitem[Wang et~al.(2026{\natexlab{b}})Wang, Yuan, Lin, Zhang, Tang, Xiao, and Zhuang]{wang2026crossviewsuite}
Wei Wang, Yuqian Yuan, Tianwei Lin, Wenqiao Zhang, Siliang Tang, Jun Xiao, and Yueting Zhuang.
\newblock Crossview suite: Harnessing cross-view spatial intelligence of {MLLMs} with dataset, model and benchmark.
\newblock \emph{arXiv preprint arXiv:2605.18621}, 2026{\natexlab{b}}.

\bibitem[Wu et~al.(2026{\natexlab{a}})Wu, Huang, Chen, Zhang, Wang, and Xie]{wu2026spatialscore}
Haoning Wu, Xiao Huang, Yaohui Chen, Ya Zhang, Yanfeng Wang, and Weidi Xie.
\newblock {SpatialScore}: Towards comprehensive evaluation for spatial intelligence.
\newblock In \emph{Proceedings of the IEEE/CVF Conference on Computer Vision and Pattern Recognition (CVPR)}, pages 31029--31041, 2026{\natexlab{a}}.

\bibitem[Wu et~al.(2026{\natexlab{b}})Wu, Wang, Wang, Yang, Pollefeys, and Zhang]{wu2026osi}
Mingrui Wu, Zhaozhi Wang, Fangjinhua Wang, Jiaolong Yang, Marc Pollefeys, and Tong Zhang.
\newblock From indoor to open world: Revealing the spatial reasoning gap in {MLLMs}.
\newblock In \emph{Proceedings of the IEEE/CVF Conference on Computer Vision and Pattern Recognition (CVPR)}, pages 16789--16799, 2026{\natexlab{b}}.

\bibitem[Wu et~al.(2026{\natexlab{c}})Wu, Liu, Liu, and Shen]{wu2026stthink}
Peiran Wu, Yunze Liu, Miao Liu, and Junxiao Shen.
\newblock {ST-Think}: How multimodal large language models reason about {4D} worlds from ego-centric videos.
\newblock In \emph{Proceedings of the IEEE/CVF Winter Conference on Applications of Computer Vision (WACV)}, pages 5174--5183, 2026{\natexlab{c}}.

\bibitem[Xu et~al.(2026)Xu, Wang, Tang, Chen, Wang, Chu, Feiszli, and Liang]{xu2026multispatial}
Runsen Xu, Weiyao Wang, Hao Tang, Xingyu Chen, Xiaodong Wang, Fu-Jen Chu, Matt Feiszli, and Kevin~J. Liang.
\newblock {Multi-SpatialMLLM}: Multi-frame spatial understanding with multi-modal large language models.
\newblock In \emph{Proceedings of the IEEE/CVF Conference on Computer Vision and Pattern Recognition (CVPR)}, pages 31078--31088, 2026.

\bibitem[Yang et~al.(2025)Yang, Yang, Gupta, Han, Fei-Fei, and Xie]{yang2024vsibench}
Jihan Yang, Shusheng Yang, Anjali~W. Gupta, Rilyn Han, Li Fei-Fei, and Saining Xie.
\newblock Thinking in space: How multimodal large language models see, remember, and recall spaces.
\newblock In \emph{CVPR}, 2025.
\newblock arXiv:2412.14171.

\bibitem[Yang et~al.(2026)Yang, Xu, Xie, Yang, Li, Lin, Zhu, Chen, Duan, Yue, Lin, Wang, and Pang]{yang2025mmsi}
Sihan Yang, Runsen Xu, Yiman Xie, Sizhe Yang, Mo Li, Jingli Lin, Chenming Zhu, Xiaochen Chen, Haodong Duan, Xiangyu Yue, Dahua Lin, Tai Wang, and Jiangmiao Pang.
\newblock {MMSI-Bench}: A benchmark for multi-image spatial intelligence.
\newblock In \emph{ICLR}, 2026.
\newblock arXiv:2505.23764.

\bibitem[Yu et~al.(2026)Yu, Tang, Liu, Li, Bai, Zhou, Lin, Xuan, and Yokoya]{yu2026mindedit}
Leyuan Yu, Xiao Tang, Minghao Liu, Xinyuan Li, Xiaokai Bai, Sheng Zhou, Qunshu Lin, Weihao Xuan, and Naoto Yokoya.
\newblock {MindEdit-Bench}: Benchmarking object-level counterfactual spatial reasoning in {VLMs} from in-the-wild photos.
\newblock \emph{arXiv preprint arXiv:2607.00491}, 2026.

\bibitem[Zhang et~al.(2026)Zhang, Corcodel, Hori, Cherian, and Zhao]{zhang2025spinbench}
Yuyou Zhang, Radu Corcodel, Chiori Hori, Anoop Cherian, and Ding Zhao.
\newblock Spinbench: Perspective and rotation as a lens on spatial reasoning in {VLMs}.
\newblock In \emph{ICLR}, 2026.
\newblock arXiv:2509.25390.

\bibitem[Zhao et~al.(2026)Zhao, Zhang, Xu, Chang, Chen, Li, Sun, and Wei]{zhao2026spacemind}
Ruosen Zhao, Zhikang Zhang, Jialei Xu, Jiahao Chang, Dong Chen, Lingyun Li, Weijian Sun, and Zizhuang Wei.
\newblock {SpaceMind}: Camera-guided modality fusion for spatial reasoning in vision-language models.
\newblock In \emph{Proceedings of the IEEE/CVF Conference on Computer Vision and Pattern Recognition (CVPR)}, pages 16811--16822, 2026.

\bibitem[Zhong et~al.(2026)Zhong, Zhu, Zeng, Li, Chen, Geng, Shi, Ye, Lin, Chen, and Shen]{zhong2026reasonmatch}
Hao Zhong, Muzhi Zhu, Shenyan Zeng, Anzhou Li, Cong Chen, Hua Geng, Duochao Shi, Wentao Ye, Tao Lin, Hao Chen, and Chunhua Shen.
\newblock Eliciting complex spatial reasoning in {MLLMs} through wide-baseline matching.
\newblock In \emph{Proceedings of the IEEE/CVF Conference on Computer Vision and Pattern Recognition (CVPR)}, pages 16768--16778, 2026.

\end{thebibliography}
}
\end{document}